\documentclass{arxivtmpl}

\usepackage[T1]{fontenc}
\usepackage{xspace}
\usepackage{float}
\usepackage{placeins}
\usepackage{needspace}
\usepackage{url}
\usepackage{longtable}
\usepackage{fontawesome5}

\newcommand{\widetablesize}{\footnotesize}
\usepackage{tikz}
\usepackage{algorithm,algpseudocode}

\newcommand{\modelname}{STARFlow Policy}

\providecommand{\widetablesize}{\small}

\newcommand{\robotwintablestyle}{%
  \footnotesize
  \setlength{\tabcolsep}{2pt}%
  \renewcommand{\arraystretch}{0.98}%
}
\newcommand{\robotwintablebreak}{\clearpage}
\NewDocumentEnvironment{robotwintable}{m m m +m +b}{%
  \begin{table}[!ht]
  \centering
  \caption{#1}\label{#2}
  \robotwintablestyle
  \begin{tabular*}{\linewidth}{@{\extracolsep{\fill}}#3@{}}
  #4
  #5
  \end{tabular*}
  \end{table}
}{}

\renewcommand{\robotwintablebreak}{}
\RenewDocumentEnvironment{robotwintable}{m m m +m +b}{%
  \robotwintablestyle
  \setlength{\LTcapwidth}{\linewidth}%
  \setlength{\LTleft}{\fill}%
  \setlength{\LTright}{\fill}%
  \begin{longtable}{@{\extracolsep{\fill}}#3@{}}
  \caption{#1}\label{#2}\\
  #4
  \endfirsthead
  \caption[]{\emph{Continued from previous page.}}\\
  #4
  \endhead
  #5
  \end{longtable}
}{}

\definecolor{titlered}{HTML}{A90533}
\renewcommand{\titlefont}{\normalfont\bfseries\fontsize{21}{26}\selectfont\color{titlered}}
\renewcommand\Affilfont{\sffamily\mdseries}

\newif\ifnarrowfigs \narrowfigstrue
\makeatletter
\newif\if@narrowfloat
\AddToHook{env/figure/begin}{\ifnarrowfigs\@narrowfloattrue\fi}
\g@addto@macro\@floatboxreset{\if@narrowfloat\setlength{\linewidth}{0.6\textwidth}\fi}
\providecommand\@LN[2]{}
\providecommand\@LN@col[1]{}
\makeatother

\title{\modelname: Learning Robot Actions with Normalizing Flows}

\author[1]{Ruichen Deng}
\author[1]{Mutian Tong}
\author[2]{Qinyu Zhao}
\author[1]{Wanxi Dong}
\author[1]{Yong-Hyun Park}
\author[2]{Liang Zheng}
\author[1]{Lingjie Liu}
\author[1]{Jiatao Gu}
\affil[1]{University of Pennsylvania}
\affil[2]{Australian National University}
\authornote{\hypersetup{urlcolor=black}%
  \href{https://starflow-policy.github.io/}{\faGlobe~\underline{\textbf{Project Page}}}\qquad
  \href{https://github.com/GMLR-Penn/STARFlow-Policy}{\faGithub~\underline{\textbf{GitHub}}}}

\begin{document}

\raggedbottom
\clubpenalty=10000
\widowpenalty=10000
\displaywidowpenalty=10000

\maketitle
\thispagestyle{firstpagestyle}
\enlargethispage{4\baselineskip}

\noindent\begin{minipage}{\linewidth}
  \captionsetup{type=figure}
  \centering
\includegraphics[width=\linewidth]{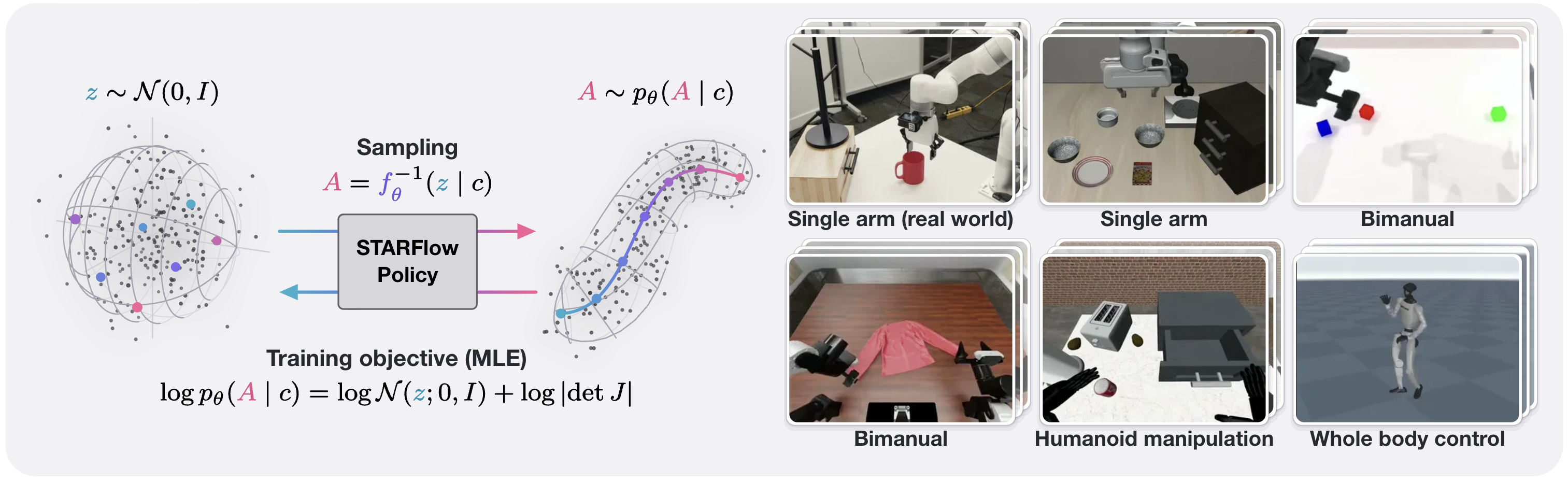}
\caption{\textbf{Learning and sampling an action chunk with \modelname.}
Given conditions, an invertible autoregressive normalizing flow maps action chunks to Gaussian latents for maximum-likelihood training. At inference, the inverse flow transforms Gaussian noise into continuous action chunks.}
\label{fig:action_flow}

\end{minipage}\par
\addvspace{0.65\baselineskip}
\begin{abstract}
We introduce \textbf{\modelname}, a generative model that uses autoregressive normalizing flows to learn the joint distribution of a robot's next several continuous actions given its observations and task.
Building on recent advances in TARFlow-based image generation, we model each action chunk with invertible Transformer blocks that alternate between forward and reverse temporal order.
The flow evaluates the exact log-likelihood of a chunk in one pass. We maximize this likelihood end to end on noise-smoothed demonstrations and invert the flow to sample action chunks at inference.
With a pretrained vision--language backbone, the model can state its next subtask in words and then sample continuous actions conditioned on that plan within a single autoregressive sequence.
For reinforcement learning, we use the plan probability and the conditional density of the chunk as originally sampled to compute a joint policy ratio.
On bimanual block handover, fine-tuning with binary rewards improves test success both with and without plans.
The same formulation controls a physical arm during drawer manipulation and a simulated humanoid that replans whole-body joint targets from proprioceptive feedback and either a language instruction or sparse motion targets.
\end{abstract}

\section{Introduction}
\label{sec:introduction}
In agentic robotics, a general-purpose language model can decompose a task into subtasks and execute its plan by selecting robot skills~\cite{ichter2023saycan} or writing programs that call control primitives~\cite{liang2023codeaspolicies}.
Consider a robot whose plan calls for passing a block from its left gripper to its right. The two arms must meet at a handover location, and the left gripper must hold the block until the right has secured it.
A skill call delegates these decisions to a controller. An agent that participates directly in control needs an \emph{action model} to perform this System~1 role, turning the intended subtask and the robot's observations into coordinated motor commands.

Several trajectories can accomplish the same handover. The grippers can meet at different locations, provided their movements agree in space and time. A short sequence of controls, or \emph{an action chunk}, is therefore a useful unit of prediction.
RT-2 encodes actions as tokens for a vision--language model (VLM)~\cite{brohan2023rt2}, while Diffusion Policy learns a distribution over action chunks in continuous space~\cite{chi2023diffusionpolicy}.
The $\pi$ family connects VLMs to continuous control through a flow-matching action expert~\cite{black2024pi0} and can guide actions with a predicted subtask~\cite{black2025pi05} or a visual subgoal~\cite{intelligence2026pi07}.
Demonstrations provide examples of which commands to issue, while the robot's own attempts provide a different signal through task rewards~\cite{intelligence2025pi06}. We seek an action model that can learn from both sources and take a language plan as context when one is available.

We introduce \textbf{\modelname}, an autoregressive normalizing flow that learns the joint density of an action chunk given the robot's observations and task (Fig.~\ref{fig:action_flow}).
Our design draws on normalizing-flow policies for control~\cite{nfp,tarasov2025nina,romanflow}, TARFlow and STARFlow for images~\cite{zhai2025tarflow,gu2025starflow}, and STARFlow-V for video~\cite{gu2025starflowv}.
One continuous token represents all controls issued at a given time step. Invertible Transformer blocks traverse these tokens in alternating temporal directions, so the first command can depend on latents for later steps in the same movement.
To learn from demonstrations, we map each Gaussian-perturbed action chunk to latent coordinates and maximize its exact log-likelihood, which the flow evaluates in one pass.
Inverting the flow therefore samples from the noise-smoothed action distribution. Following TARFlow~\cite{zhai2025tarflow}, we use Tweedie's formula~\cite{efron2011tweedie} to estimate the clean action chunk from that sample before execution.

The robot can also choose the subtask that guides its next movement. After grasping the block, for example, it can generate \emph{``Transfer the red block to the right arm''} and condition the next two-arm motion on those words.
Prior work has explored continuous latents for language and reasoning~\cite{zhang2025tarflowlm,tu2026nfcot} and sequences that mix text with continuous outputs~\cite{zhou2025transfusion}.
We use a pretrained VLM as the deep autoregressive block. Following the mixed-sequence design of STARFlow2~\cite{shen2026starflow2}, the backbone that predicts each word of the plan then predicts the mean and scale of each action latent in the same sequence.
Between subtask changes, the policy can proceed directly to actions under its last plan.

Once the robot attempts the task, its outcome provides a second source of supervision. We retain the action chunk as sampled, before denoising. For a decision that includes a plan, the probability of its words multiplied by the conditional density of the chunk gives the joint likelihood of that decision.
Evaluating it under the current and pre-update policies gives a single ratio for group relative policy optimization (GRPO)~\cite{shao2024deepseekmath}. An action-only policy uses the ratio of the chunk densities alone.

On the official RoboTwin~2.0 Easy block-handover test~\cite{chen2025robotwin2}, fine-tuning with binary rewards raises success from 64\% to 92\% without plans and from 62\% to 88\% with plans, each relative to its own imitation checkpoint.
We also evaluate the policy on a physical xArm, where it opens a drawer and places a cube inside.
On a simulated Unitree G1, a policy instructed to walk forward while waving its right hand replans targets for all 29 joints as new proprioceptive observations arrive (Fig.~\ref{fig:g1_rollouts}). A separate policy uses the same joint interface to track target poses for the head and wrists.

\noindent Our contributions are threefold.
\begin{itemize}
    \item We model the joint distribution of a continuous action chunk with STARFlow, representing all controls issued at each time step as a single token. STARFlow's invertible autoregressive blocks traverse these tokens in alternating temporal directions, so even the first command can depend on latent variables for later steps in the same sampled movement. The flow also evaluates the exact joint log-likelihood of an observed chunk in one pass.
    \item We train one backbone to generate optional subtask text and the continuous action latents that follow it. The joint likelihood of the plan and the sampled action chunk gives one policy ratio per decision for learning from task rewards.
    \item We extend the action model from manipulation to language-driven whole-body control. Training at multiple replanning points in each demonstration lets the policy share a single instruction and state history across predictions. At deployment it caches each new observation and replans joint targets directly throughout the movement.
\end{itemize}

\section{Background}
\label{sec:preliminaries}

\paragraph{Robot action models.}
An action model predicts a short sequence of commands, or \emph{action chunk} $A_t=(a_t,\ldots,a_{t+H-1})$, from the task goal and observations available when the robot replans. We denote this context by $c_t$. Each command may specify an end-effector motion and gripper command for a manipulator, or a set of joint targets for a humanoid.
OpenVLA-OFT~\cite{kim2025oft} predicts the chunk in parallel by minimizing the regression loss $\mathcal{L}_{\mathrm{OFT}}=\mathbb{E}\big[\lVert g_\theta(c_t)-A_t\rVert_1\big]$ on demonstrations.
A generative policy can sample different continuations from the same context. Diffusion Policy~\cite{chi2023diffusionpolicy} samples a chunk by iteratively denoising Gaussian noise conditioned on the observations. Flow-matching policies such as $\pi_0$~\cite{black2024pi0}, GR00T N1~\cite{nvidia2025gr00tn1}, and SmolVLA~\cite{shukor2025smolvla} learn a velocity field~\cite{lipman2022flowmatching}.
For a demonstrated chunk $A_t$ and a Gaussian draw $\epsilon\sim\mathcal{N}(0,I)$, the interpolation $X_\tau=(1-\tau)\epsilon+\tau A_t$ has velocity $A_t-\epsilon$. The training objective is
\begin{equation}
\mathcal{L}_{\mathrm{FM}}
= \mathbb{E}_{(c_t,A_t),\tau,\epsilon}
  \bigl[\lVert v_\theta(X_\tau,\tau,c_t)-(A_t-\epsilon)\rVert_2^2\bigr].
\label{eq:flow_matching_loss}
\end{equation}
At inference, the policy draws fresh noise and integrates the learned velocity field from $\tau=0$ to $1$ to generate an action chunk.
The robot can execute a prefix of this sequence before replanning with fresh observations.

\vspace{-8pt}\paragraph{Normalizing flows.}
A normalizing flow~\cite{dinh2016density,papamakarios2017maf} models a continuous variable $x\in\mathbb{R}^d$ with an invertible map $z=f_\theta(x)$ and a base density $p_0$ for $z$, typically a standard Gaussian.
The log-density of $x$ follows from a change of variables,
\begin{equation}
\log p_\theta(x)
= \log p_0(z)
+ \log\left|\det J_{f_\theta}(x)\right|,
\label{eq:change_of_variables}
\end{equation}
where the Jacobian determinant accounts for the local change in volume under $f_\theta$.
Training maximizes the exact log-likelihood of the observations. To generate a sample, we draw $z\sim p_0$ and compute $x=f_\theta^{-1}(z)$.
In an affine autoregressive block~\cite{kingma2016improved,papamakarios2017maf}, the preceding coordinates $x_{<i}$ determine a shift $\mu_i$ and a positive scale $\sigma_i$, giving $z_i=(x_i-\mu_i)/\sigma_i$. The Jacobian is triangular, with diagonal entries $1/\sigma_i$. TARFlow~\cite{zhai2025tarflow} uses a causal Transformer to compute all shifts and scales in parallel when an image patch sequence is observed. During sampling, the inverse generates one position at a time because its output supplies context for the next position. Reversing the patch order between blocks lets information travel in both directions.

When data concentrate near a low-dimensional manifold, a flow can increase their likelihood by concentrating density more tightly around the manifold~\cite{loaiza2022manifold}. TARFlow~\cite{zhai2025tarflow} smooths the training data with a small amount of Gaussian noise, $y=x+\eta\epsilon$ with $\epsilon\sim\mathcal{N}(0,I)$. If $q_\eta$ denotes the density of $y$, Tweedie's formula~\cite{efron2011tweedie} gives the posterior mean of the clean sample,
\begin{equation}
\mathbb{E}[x\mid y] = y + \eta^2 \nabla_y \log q_\eta(y).
\label{eq:tweedie_identity}
\end{equation}
The score $\nabla_y\log q_\eta(y)$ is a vector with one component per input coordinate. After sampling, TARFlow uses the score of its learned density in Eq.~\eqref{eq:tweedie_identity} to estimate the clean sample.

STARFlow~\cite{gu2025starflow} applies autoregressive flows to the latent sequence of an image autoencoder. A deep block first generates an intermediate sequence from noise. Shallow autoregressive blocks then transform the sequence into image latents. STARFlow applies classifier-free guidance to the deep block's conditional and unconditional Gaussian predictions.
STARFlow-V~\cite{gu2025starflowv} extends this design to video latents, using the deep block to carry causal context across frames and the shallow blocks to model spatial dependencies within each frame.

\section{\modelname}
\label{sec:method}

\subsection{A normalizing flow for action chunks}
\label{sec:flow_architecture}
\label{sec:conditioning}

We model the next $H$ commands $A_t=(a_t,\ldots,a_{t+H-1})$ jointly given the context $c_t$ available when the robot replans. STARFlow models images in a compressed latent space~\cite{gu2025starflow}. Robot commands are already low-dimensional, so we represent all $d_a$ controls issued at one time step as a single continuous token and apply TARFlow's autoregressive blocks~\cite{zhai2025tarflow} along the time axis. In manipulation, images, proprioception, and an instruction condition a seven-dimensional end-effector and gripper command on LIBERO or a 14-dimensional command for both arms and grippers on RoboTwin. On the Unitree G1, each token specifies 29 joint targets. For three-point tracking, $c_t$ includes ten proprioceptive frames and a 16-frame reference trajectory for the head and wrists. For text-to-action, it includes the instruction and the state history since it was issued.

\begin{figure*}[t]
\centering
\includegraphics[width=\linewidth,trim=0 80 10 0,clip]{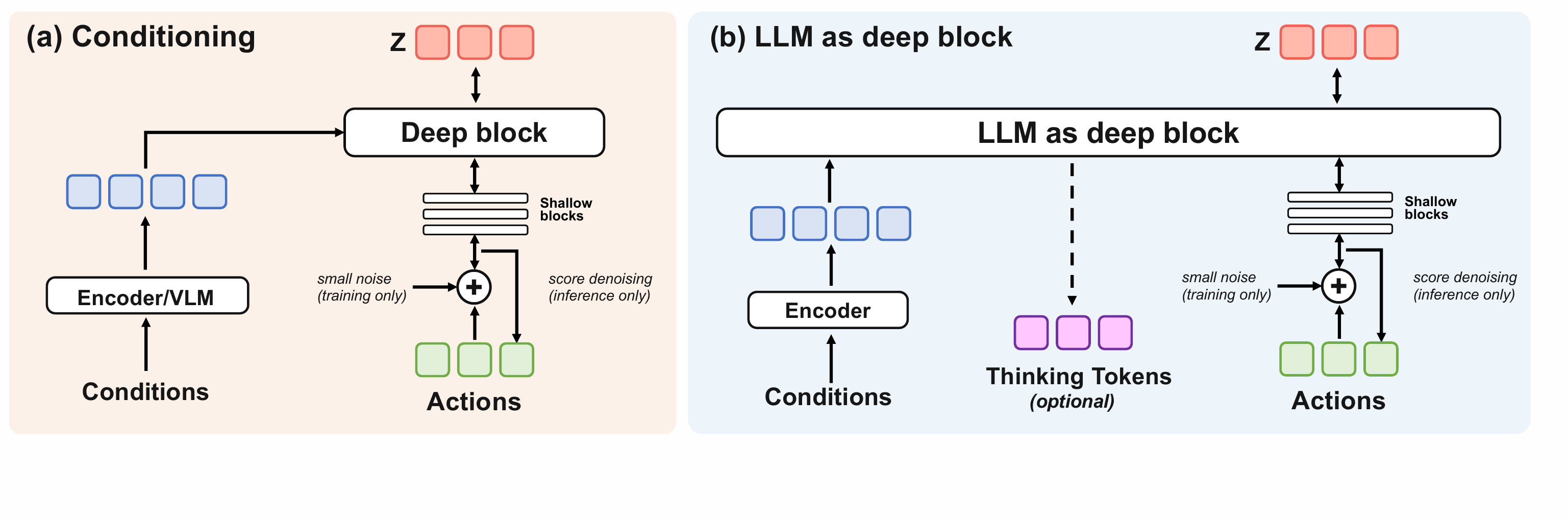}
\caption{\textbf{Conditioning the action flow.} \textbf{(a)} An encoder supplies observation and goal features to a dedicated deep block. \textbf{(b)} A pretrained vision--language backbone serves as the deep block and can generate a language plan, then condition the action latents on that plan. In both variants the shallow autoregressive blocks map between action latents and controls.}
\label{fig:architecture}
\end{figure*}

Let $\mathbf a$ be the channel-normalized chunk and $\tilde{\mathbf a}$ its noise-perturbed version during training, or the sampled proposal before denoising at inference (Sec.~\ref{sec:training}). The shallow blocks map the chunk to a latent sequence $\mathbf u=s_\phi(\tilde{\mathbf a})$. The deep block models this sequence in chronological order, $p_\theta(\mathbf u\mid c_t)=\prod_{j=1}^{H}p_\theta(u_j\mid c_t,u_{<j})$, predicting a diagonal Gaussian at each step. An encoder can supply the context to a dedicated deep block, or a pretrained vision--language model can itself serve as the deep block (Fig.~\ref{fig:architecture}). By change of variables, the joint log-density of the chunk is
\begin{equation}
\log q_{\theta,\phi}(\tilde{\mathbf a}\mid c_t)
= \log p_\theta(\mathbf u\mid c_t)
+ \log\left|\det J_{s_\phi}(\tilde{\mathbf a})\right|.
\label{eq:action_density}
\end{equation}
For an observed chunk, each block computes its shifts and scales at all positions in parallel, giving the exact joint log-density in one pass.

At inference, the deep block samples $u_1,\ldots,u_H$ in order, and the shallow blocks decode the chunk in alternating temporal directions. To see how later latents can affect the first command, consider four steps and a single right-to-left shallow block. It decodes $\tilde a_4$ from $u_4$, then $\tilde a_3$ and $\tilde a_2$ in turn. At position 1, those three decoded values determine the shift and scale in $\tilde a_1=\mu_1+\sigma_1\odot u_1$. Even with $u_1$ fixed, a different draw of $u_2,u_3,u_4$ can therefore change the first proposal. Each right-to-left block in the full stack creates this dependence in its own coordinates.

Taking the first entry of a sampled chunk gives a draw from the first-step marginal of the proposal density. In a handover, the initial reach can therefore vary with where the grippers meet in the sampled continuation, using only the observations available at time $t$. When replanning every step, the robot executes the first command after denoising and samples a new chunk once the next observation arrives.

\subsection{Learning actions and language plans}
\label{sec:training}

Demonstrated controls often concentrate in narrow regions of action space, as when a gripper stays closed throughout a reach. Following TARFlow~\cite{zhai2025tarflow}, we perturb each normalized action chunk with Gaussian noise $\epsilon\sim\mathcal N(0,I)$ and minimize its negative log-likelihood per coordinate,
\begin{equation}
\tilde{\mathbf a}=\mathbf a+\eta\epsilon,\quad
\mathcal L_{\mathrm{act}}=-\tfrac{1}{H d_a}\mathbb E_{\mathcal D,\epsilon}
\bigl[\log q_{\theta,\phi}(\tilde{\mathbf a}\mid c_t)\bigr].
\label{eq:training_loss}
\end{equation}
We choose $\eta$ below the scale of meaningful control differences and optimize the flow and its trainable conditioning modules end to end.

Following STARFlow2~\cite{shen2026starflow2}, we use the VLM in Fig.~\ref{fig:architecture}(b) to generate a subtask plan and continuous actions in one sequence. On RoboTwin, each query includes the last plan in $c_t$. At the start of a subtask, the target text $Y$ is its caption followed by an end-of-plan token. During the rest of the subtask, $Y$ consists of the end token alone. This teaches the policy when to update its plan and when to act under the plan it already has. At inference, it carries its own last nonempty plan into the next query.

In one teacher-forced pass, the same backbone predicts the text tokens and, conditioned on them, the Gaussian parameters for the action latents. We train with token cross-entropy on $Y$ and the conditional flow loss in Eq.~\eqref{eq:training_loss}. Together, the two outputs define the joint likelihood
\begin{equation}
p_{\theta,\phi}(Y,\tilde{\mathbf a}\mid c_t)
= p_\theta(Y\mid c_t)\,q_{\theta,\phi}(\tilde{\mathbf a}\mid c_t,Y).
\label{eq:plan_action}
\end{equation}

The deep block caches the attention keys and values (KV) of the conditioning prefix, including any generated plan. At step $j$ we sample $u_j=\mu_j+\sigma_j\odot z_j$, with $z_j\sim\mathcal N(0,I)$. Feeding back only $u_j$ extends the cache and predicts the parameters for the next step. Each shallow inverse uses its own cache in its traversal order.

We compute the score for Tweedie denoising as we decode the chunk (Alg.~\ref{alg:score_decode}). In TARFlow block $d$, the causal Transformer $f_d$ returns the shift $\mu_{d,j}$ and scale $\sigma_{d,j}>0$ from $\mathbf x_{d,<j}$. In the block's decoding order, $<j$ denotes positions $1,\ldots,j-1$ in a left-to-right block and $H,\ldots,j+1$ in a right-to-left block. The deep block applies its shift and scale to a Gaussian draw, and each shallow block applies its own shift and scale to the preceding block's output at the same position.

The change of variables from $\mathbf x_d$ to $\mathbf x_{d-1}$ has a triangular Jacobian in the block's decoding order, with diagonal entries $1/\sigma_{d,j,k}$ for action channel $k$. The log-determinant term in Eq.~\eqref{eq:change_of_variables} is therefore the negative sum of the log scales. Its gradient adds to the incoming score transformed by the block's vector--Jacobian product. The final block delivers the action proposal $\tilde{\mathbf a}=\mathbf x_D$ together with its exact score, so denoising never revisits an earlier block. This could allow the deep block to start a new planning request while the shallow blocks finish the current chunk.

\begin{algorithm}[t]
\caption{Action decoding with blockwise scores}
\label{alg:score_decode}
\small
\begin{algorithmic}
\Require Context $c_t$, optional plan $Y$, smoothing scale $\eta$
\State Condition the deep block $f_1$ on $c_t$ and any plan $Y$
\State Draw $\mathbf x_0\sim\mathcal N(0,I)$ and set $\mathbf s_0\gets-\mathbf x_0$
\For{$d=1,\ldots,D$}
  \For{each position $j$ in the block's decoding order}
    \State $(\mu_{d,j},\sigma_{d,j})\gets f_d(\mathbf x_{d,<j})$
    \State $x_{d,j}\gets\mu_{d,j}+\sigma_{d,j}\odot x_{d-1,j}$
  \EndFor
  \State $\mathbf s_d\gets\nabla_{\mathbf x_d}\!\left[\left\langle\operatorname{stopgrad}(\mathbf s_{d-1}),\mathbf x_{d-1}(\mathbf x_d)\right\rangle-\sum_{j,k}\log\sigma_{d,j,k}\right]$
\EndFor
\State \Return $\hat{\mathbf a}=\mathbf x_D+\eta^2\mathbf s_D$ \Comment{Tweedie correction}
\end{algorithmic}
\end{algorithm}

\subsection{Reinforcement learning}
\label{sec:rl}

We use group relative policy optimization (GRPO)~\cite{shao2024deepseekmath} to fine-tune both policies on RoboTwin block handover, starting each from its own imitation checkpoint. For each scene seed, we sample eight rollouts from the same initial conditions at temperature one. At each decision, we store the sampled action chunk $\tilde{\mathbf a}$ in normalized coordinates, along with the sampled text $Y$ for the policy with plans. To execute the chunk, we apply the Tweedie correction in Eq.~\eqref{eq:tweedie_identity}, restore control units, and clip the commands. Each episode earns one for a successful handover and zero otherwise. We skip groups in which all eight rollouts succeed or all eight fail. Within each remaining group, we normalize the returns and use the resulting advantage $A_i$ for every decision in episode $i$.

For the policy with plans, the sampled text and the action chunk conditioned on it form a single decision. The flow gives the density of the chunk before denoising and clipping, so we evaluate the same stored pair under the current and pre-update policies. Let $\Delta$ denote the difference between their log-likelihoods (current minus pre-update). By Eq.~\eqref{eq:plan_action}, the log ratio for decision $t$ in episode $i$ is
\begin{equation}
\log r_{it} ={} \Delta\log p_\theta(Y_{it}\mid c_{it})
               + \Delta\log q_{\theta,\phi}
                 (\tilde{\mathbf a}_{it}\mid c_{it},Y_{it}).
\label{eq:policy_ratio}
\end{equation}
The text term sums token log-probabilities through the end-of-plan token. Even when the policy emits that token immediately, the ratio accounts for its decision to continue the current subtask. The action term uses the exact joint density of the entire $16\times14$ chunk. Each policy maps the chunk through its shallow blocks and adds their log-determinant to the deep latent log-density (Eq.~\eqref{eq:action_density}). A single teacher-forced pass through each backbone scores both the text and the action latents. For the action-only policy, we omit the text term and condition the flow on $c_{it}$ alone.

We use the clipped GRPO objective with advantage $A_i$ and bounds $[0.80,1.28]$ on the joint ratio $r_{it}$.
The full update propagates gradients through the backbone, the predicted Gaussian means and scales, and the shallow transform. In a restricted update we freeze the shallow blocks and detach the scales. Both policies then map the chunk to the same latent, so the shallow log-determinants cancel and the action gradient passes through the predicted means. The denoised controls determine the rollout reward. We hold that rollout fixed during the update and recompute the reference score of each stored decision before optimization. For chunks collected in an earlier round, the denominator therefore uses the pre-update model, even if an older policy sampled the chunk.

\subsection{Long-context training and fast decoding}
\label{sec:inference}

\begin{figure*}[t]
\centering
\renewcommand{\thesubfigure}{(\alph{subfigure})}
\captionsetup[subfigure]{labelformat=simple,font=small,skip=4pt}
\begin{subfigure}[b]{.50\linewidth}
  \centering
\begingroup
\definecolor{maskContext}{HTML}{30787D}
\definecolor{maskAction}{HTML}{AE6A37}
\definecolor{maskHidden}{HTML}{E9EDEF}
\definecolor{maskInk}{HTML}{243A42}
\resizebox{.91\linewidth}{!}{%
\begin{tikzpicture}[x=1mm,y=1mm,inner sep=0pt,text=maskInk,
                every node/.style={font=\footnotesize\sffamily}]
  \node at (44,-5.1) {Keys};
  \node[rotate=90] at (3.0,-27.1) {Queries};
  \begin{scope}[shift={(20,-13.4)},x=4.05mm,y=-2.40mm]
    \fill[maskHidden] (0,0) rectangle (12,12);
    \fill[maskContext] (0,0) rectangle (2,12);
    \foreach \i in {0,...,3}
      \fill[maskContext] (2,2+\i) rectangle (3+\i,3+\i);
    \fill[maskContext] (2,6) rectangle (4,9);
    \fill[maskContext] (2,9) rectangle (6,12);
    \foreach \start in {6,9}
      \foreach \j in {0,1,2}
        \fill[maskAction] (\start,\start+\j)
          rectangle (\start+\j+1,\start+\j+1);
    \foreach \i in {1,...,11} {
      \draw[white,line width=.43pt] (\i,0) -- (\i,12);
      \draw[white,line width=.43pt] (0,\i) -- (12,\i);
    }
    \foreach \i in {2,6,9} {
      \draw[white,line width=1.3pt] (\i,0) -- (\i,12);
      \draw[white,line width=1.3pt] (0,\i) -- (12,\i);
    }
    \foreach \center/\name in {1/Text,4/States,7.5/$C_1$,10.5/$C_3$} {
      \node at (\center,-1.05) {\name};
      \node[anchor=east] at (-.42,\center) {\name};
    }
  \end{scope}

  \foreach \x/\shade/\name in {4/maskContext/Context key,31/maskAction/Own chunk key,64/maskHidden/Masked} {
    \fill[\shade] (\x,-49) rectangle (\x+2.7,-46.3);
    \node[anchor=west] at (\x+4.0,-47.65) {\name};
  }

\end{tikzpicture}%
}
\endgroup
  \caption{Attention mask during training}
  \label{fig:history_mask}
\end{subfigure}\hfill
\begin{subfigure}[b]{.47\linewidth}
  \centering
\begingroup
\definecolor{replanState}{HTML}{30787D}
\definecolor{replanAction}{HTML}{AE6A37}
\definecolor{replanInk}{HTML}{243A42}
\resizebox{.96\linewidth}{!}{%
\begin{tikzpicture}[x=1mm,y=1mm,inner sep=0pt,text=replanInk,
                    every node/.style={font=\footnotesize\sffamily}]
  \node[anchor=west,text=replanState] at (0,33) {\bfseries Persistent KV};
  \node[anchor=east] at (72,33) {Append $s_3$};
  \foreach \i/\token in {0/Text,1/$s_0$,2/$s_1$,3/$s_2$} {
    \filldraw[fill=replanState!10,draw=replanState,line width=.4pt]
      (14.4*\i,20) rectangle ++(14.4,9);
    \node at (14.4*\i+7.2,24.5) {\token};
  }
  \filldraw[fill=replanState,draw=replanState,line width=.4pt]
    (57.6,20) rectangle (72,29);
  \node[text=white] at (64.8,24.5) {$s_3$};
  \node[anchor=west,text=replanAction] at (0,13) {\bfseries Temporary KV};
  \node[anchor=east] at (72,13) {Next latent};
  \foreach \i/\token in {0/SOS,1/$u^{(3)}_0$,2/$u^{(3)}_1$} {
    \filldraw[fill=replanAction!12,draw=replanAction,line width=.4pt]
      (14.4*\i,0) rectangle ++(14.4,9);
    \node at (14.4*\i+7.2,4.5) {\token};
  }
  \draw[->,>=stealth,draw=replanInk,line width=.65pt] (45.5,4.5) -- (58.6,4.5);
  \node at (64.8,4.5) {$u^{(3)}_2$};
\end{tikzpicture}%
}
\endgroup
  \caption{KV cache at inference for $C_3$}
  \label{fig:g1_replan}
\end{subfigure}
\caption{\textbf{Shared state history for G1 text-to-action.} The three-step chunks $C_1$ and $C_3$ share the instruction and read states only through their respective start times. At $t=3$, the policy uses both caches to sample the last latent $u^{(3)}_2$ of $C_3$. Only the text and state entries persist across replans.}
\label{fig:g1_history}
\end{figure*}
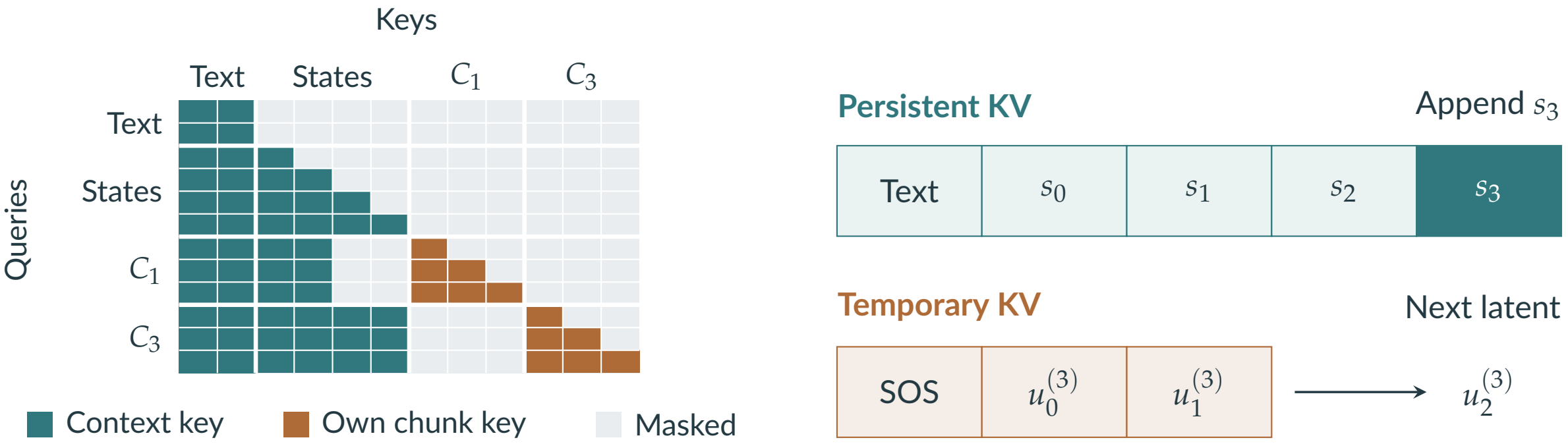

A single instruction can span several movements, such as walking, kicking, and walking again. To choose its next joint targets, the G1 policy can use its state history to infer which part of the instruction it has reached. As in earlier language-conditioned humanoid policies~\cite{shao2025langwbc,wang2026sentinel}, a motion tracker supplies the training actions. For each motion clip or captioned segment, we pack its instruction $\ell$, encoded with frozen Qwen3-0.6B~\cite{qwen32025}, and proprioceptive states $s_0,\ldots,s_{T-1}$ once. We attach $H$-step action chunks at randomly sampled starts along this history.
Let $C_t$ be the block of action tokens at start $t$. Its inputs are right-shifted deep latents $[\mathrm{SOS},u^{(t)}_0,\ldots,u^{(t)}_{H-2}]$.
As shown in Fig.~\ref{fig:history_mask}, text attends to text, and state $s_i$ attends to the instruction and states through $i$. Every slot of $C_t$ reads the instruction, states through $t$, and its own causal prefix of shifted action inputs. Chunks cannot attend to one another, even when their targets overlap.
Thus a single forward pass trains predictions $p_\theta(u^{(t)}_j\mid\ell,s_{0:t},u^{(t)}_{<j})$ at many replanning times, with exactly the information available at each decision.

At deployment, the policy takes the instruction and proprioceptive feedback as input and issues joint targets directly. Since state tokens attend only to the instruction and observed states, we encode each state once and append its keys and values to a persistent cache (Fig.~\ref{fig:g1_replan}). Each replan reads the full history since the instruction began and writes its action tokens to a temporary buffer that is discarded after the query.

The G1 predicts $H=16$ steps of whole-body joint targets spanning 0.32\,s at 50\,Hz. At replanning interval $k=1$, a fixed 200\,Hz PD controller tracks the first target for 20\,ms of simulation before the next observation. Full decoding still generates all 16 latents, inverts the shallow blocks, and evaluates the whole-chunk score.
To speed up the decoding, we distill the shallow inverse and score correction into a small Transformer. On perturbed demonstrations, a frozen flow teacher supplies latent $u_j$, hidden state $h_j$, and the refined target $\hat{\mathbf a}$ from the Tweedie correction in Eq.~\eqref{eq:tweedie_identity}. The decoder regresses this target by mean squared error using each latent and its normalized hidden state. A window embedding specifies how many future pairs $w$ each position can read.
To execute $k$ commands, we sample $\min(H,k+w)$ latents and decode the prefix in one pass. At $k=w=1$, two latents suffice for the first joint command. The decoder approximates the refined controls while the original flow retains its density over sampled latents.

\section{Experiments}
\label{sec:experiments}

We first evaluate how well a likelihood-trained policy controls a single arm, two cooperating arms, and a humanoid performing tabletop tasks. We then study what changes when the policy generates its own subtask plans or learns from a terminal reward. For simulated whole-body control, we train separate G1 policies for three-point tracking and language-conditioned movement.

\subsection{Manipulation benchmarks}
\label{sec:manipulation_results}

\begin{table*}[t]
\centering
\caption{\textbf{Manipulation success (\%).} We evaluate one checkpoint on LIBERO~\cite{liu2023libero} and LIBERO-Plus. Single-arm baseline scores come from OpenVLA-OFT~\cite{kim2025oft} and LIBERO-Plus~\cite{fei2025liberoplus}, respectively. GR-1 Tabletop and RoboTwin~2.0 baseline scores follow the starVLA evaluation tables~\cite{starvlaBenchmarks}. Our RoboTwin policies train jointly across 50 tasks. The selected baselines follow their published protocols, including single-task fine-tuning for $\pi_0$~\cite{chen2025robotwin2}. A dash marks an unreported score.}
\label{tab:manipulation}
\small
\setlength{\tabcolsep}{3pt}
\begin{minipage}[t]{0.475\textwidth}
\begin{tabular*}{\linewidth}[t]{@{\extracolsep{\fill}}lrr@{}}
\toprule
\textbf{Single-arm manipulation} & \textbf{LIBERO} & \textbf{Plus} \\
\midrule
OpenVLA~\cite{kim2024openvla} & 76.5 & 15.6 \\
$\pi_0$~\cite{black2024pi0} & 94.2 & 53.6 \\
OpenVLA-OFT~\cite{kim2025oft} & 97.1 & 69.6 \\
\textbf{\modelname} & \textbf{98.35} & \textbf{72.6} \\
\midrule
\multicolumn{2}{@{}l}{\textbf{GR-1 Tabletop}} & \textbf{Mean} \\
\midrule
\multicolumn{2}{@{}l}{GR00T-N1.6~\cite{nvidia2025gr00tn16}} & 47.6 \\
\multicolumn{2}{@{}l}{StarVLA-OFT (Qwen3)~\cite{starvla2026}} & 48.8 \\
\multicolumn{2}{@{}l}{VLAct~\cite{yang2026beyond}} & 54.0 \\
\multicolumn{2}{@{}l}{\textbf{\modelname}} & \textbf{54.2} \\
\bottomrule
\end{tabular*}
\end{minipage}\hfill
\begin{minipage}[t]{0.495\textwidth}
\begin{tabular*}{\linewidth}[t]{@{\extracolsep{\fill}}lrr@{}}
\toprule
\textbf{RoboTwin 2.0} & \textbf{Easy} & \textbf{Hard} \\
\midrule
\multicolumn{3}{@{}l}{\emph{Clean demonstrations}} \\
Diffusion Policy~\cite{chi2023diffusionpolicy} & 28.04 & 0.64 \\
DP3~\cite{Ze2024DP3} & 55.24 & 4.96 \\
$\pi_0$~\cite{black2024pi0} & 46.42 & 16.34 \\
StarVLA-OFT~\cite{starvla2026} & 50.38 & --- \\
\modelname{} (actions) & 67.2 & 8.8 \\
\midrule
\multicolumn{3}{@{}l}{\emph{Clean and randomized demonstrations}} \\
StarVLA-OFT~\cite{starvla2026} & 88.18 & 88.32 \\
\modelname{} (actions) & \textbf{91.8} & \textbf{88.6} \\
\bottomrule
\end{tabular*}
\end{minipage}
\end{table*}

Table~\ref{tab:manipulation} compares success across single-arm, bimanual, and humanoid tabletop manipulation.

\vspace{-8pt}\paragraph{Single-arm manipulation.}
On LIBERO~\cite{liu2023libero}, we use a SmolVLM encoder~\cite{marafioti2025smolvlm} to condition a dedicated flow block on camera observations and an instruction. The policy generates ten steps of end-effector and gripper commands at a time. It succeeds in 1,967 of 2,000 episodes (98.35\%) across four suites. On LIBERO-Plus~\cite{fei2025liberoplus}, the same checkpoint succeeds on 72.6\% of 10,030 perturbed instances without further training. Sensitivity varies with the perturbation. Success reaches 96.9\% under lighting changes and falls to 53.8\% when the robot's initial state changes. Supplemental Tables~\ref{tab:supp_libero} and \ref{tab:supp_plus} give the suite and perturbation breakdowns.

\vspace{-8pt}\paragraph{Bimanual manipulation.}
On RoboTwin 2.0~\cite{chen2025robotwin2}, each policy generates 16 steps of 14-dimensional commands for both arms. Training the action-only policy on clean demonstrations gives 67.2\% success on Easy and 8.8\% on Hard. Adding randomized demonstrations raises these rates to 91.8\% and 88.6\%, respectively. For reference, $\pi_0$ reports 16.34\% on Hard with clean data, and StarVLA-OFT reports 88.32\% with both training sets. Adding randomized demonstrations changes the quantity and diversity of training.

\vspace{-8pt}\paragraph{Humanoid tabletop manipulation.}
GR-1 Tabletop evaluates dexterous manipulation across 24 tasks. \modelname{} averages 54.2\% success. For comparison, the benchmark reports 48.8\% for StarVLA-OFT with a Qwen3 backbone and 54.0\% for VLAct~\cite{starvlaBenchmarks}.

\begin{figure*}[t]
\centering
\includegraphics[width=\linewidth]{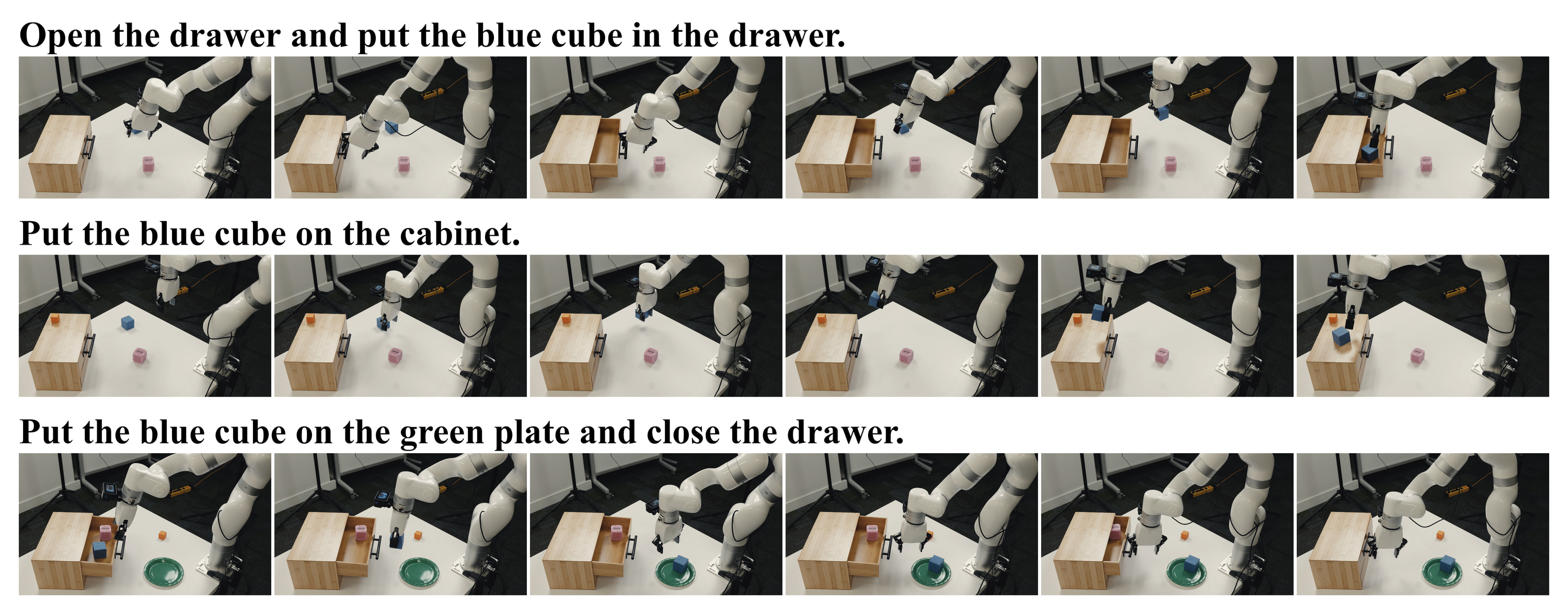}
\caption{\textbf{Real-world xArm rollout.} We evaluate STARFlow Policy on three real-world tasks spanning pick-and-place and contact-rich drawer manipulation. Frames run from left to right in time.}
\label{fig:xarm_rollout}
\end{figure*}

\vspace{-8pt}\paragraph{Real-world manipulation.}
We evaluate STARFlow Policy on the UFACTORY xArm 7 across three tasks: opening a drawer and placing a blue cube inside, placing the cube on the cabinet, and placing the cube on a green plate before closing the drawer (Figure~\ref{fig:xarm_rollout}). We collect 48 demonstrations per task and fine-tune the policy with a pretrained Qwen3-VL-4B-Instruct backbone using LoRA. The policy achieves success rates of 50\%, 56\%, and 71\%, respectively.
In a separate comparison using 50 demonstrations per task (Table~\ref{tab:xarm_comparison}), \modelname{} with a $\pi_{0.5}$ backbone places the red cup on the cabinet in 19/20 trials when the cup starts upright and 15/20 when it starts on its side. The $\pi_{0.5}$ baseline succeeds in 14/20 and 8/20 trials, respectively.

\begin{table*}[htbp]
\centering
\caption{\textbf{Real-world manipulation success.} We fine-tune each policy with LoRA on 50 demonstrations per task. Entries give successes in 20 episodes and the corresponding rate. Bold with a star marks the highest rate for each task; bold without a star marks the second highest.}
\label{tab:xarm_comparison}
\small
\setlength{\tabcolsep}{4pt}
\begin{tabular*}{\linewidth}{@{\extracolsep{\fill}}lcccc@{}}
\toprule
& put the blue cube & \multicolumn{2}{c}{put the red cup on the cabinet} & hang the red cup \\
\cmidrule(lr){3-4}
  & on the cabinet & Initially upright & Initially on its side & on the mug tree \\
\midrule
StarVLA-OFT~\cite{starvla2026} & 4/20 (20\%) & 11/20 (55\%) & 1/20 (5\%) & 2/20 (10\%)\\
$\pi_{0.5}$~\cite{black2025pi05} & \textbf{18/20 (90\%)\textsuperscript{*}} & 14/20 (70\%) & 8/20 (40\%) & 6/20 (30\%) \\
\midrule
\modelname{} (Qwen3) & 11/20 (55\%) & \textbf{16/20 (80\%)} & \textbf{10/20 (50\%)} & \textbf{8/20 (40\%)} \\
\modelname{} ($\pi_{0.5}$) & \textbf{17/20 (85\%)} & \textbf{19/20 (95\%)\textsuperscript{*}} & \textbf{15/20 (75\%)\textsuperscript{*}} & \textbf{12/20 (60\%)\textsuperscript{*}} \\
\bottomrule
\end{tabular*}
\end{table*}

\subsection{Subtask plans during execution}
\label{sec:plan_results}

\begin{table}[htbp]
\centering
\caption{\textbf{Effect of generated subtask plans.} We evaluate RoboTwin~2.0~\cite{chen2025robotwin2}, using clean training demonstrations and ten test episodes per task per split. The lower panel groups Easy results by the mean number of annotated subtasks per demonstration.}
\label{tab:subtask_plans}
\small
\setlength{\tabcolsep}{2pt}
\begin{tabular*}{\linewidth}{@{\extracolsep{\fill}}lrrr@{}}
\toprule
Split & Actions only (\%) & With plans (\%) & $\Delta$ (pp) \\
\midrule
Easy & 67.2 & 72.0 & $+4.8$ \\
Hard & 8.8 & 10.8 & $+2.0$ \\
\midrule
Mean subtasks & Tasks & Net successes & Easy $\Delta$ (pp) \\
\midrule
$\leq 2.5$ & 15 & $+16$ & $+10.7$ \\
$(2.5, 4]$ & 25 & $+12$ & $+4.8$ \\
$>4$ & 10 & $-4$ & $-4.0$ \\
\bottomrule
\end{tabular*}
\end{table}

Across the 50 tasks, the policy with plans completes 24 more episodes on Easy and 10 more on Hard than the action-only policy (Table~\ref{tab:subtask_plans}). The largest Easy gain occurs on tasks averaging at most 2.5 annotated subtasks. On the ten tasks averaging more than four, the policy with plans completes four fewer episodes. On Easy, 18 tasks improve and 16 decline. On Hard, 13 improve and six decline. The direction of change across tasks is inconclusive on both splits (two-sided sign test excluding ties, $p=0.86$ on Easy and $p=0.17$ on Hard).

The generated plans also let us inspect which hand and object the policy selects as an episode unfolds. In one block handover, the policy first calls for a left-hand grasp, then a transfer to the right hand at step~64. Its next two plans specify release with the left hand (step~160) and placement on the blue pad with the right hand (step~176). Between plan changes, it can proceed directly to actions, using its last nonempty plan as context.

\subsection{Reinforcement learning}
\label{sec:reward_results}

\begin{figure}[htbp]
\centering
\includegraphics[width=\linewidth,trim=0 0 0 80bp,clip]{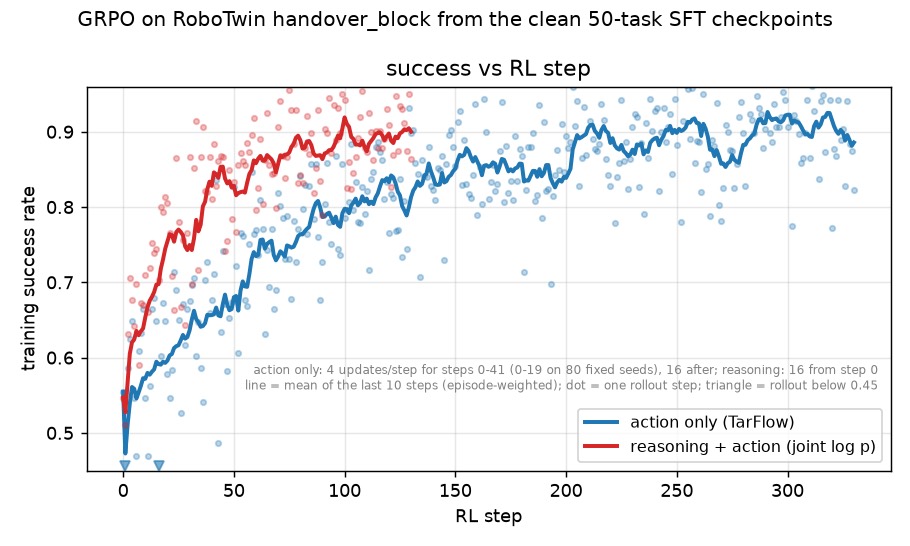}
\caption{\textbf{GRPO on block handover.} Dots show training success at each RL step. Downward triangles mark values below 45\%. Lines average the last ten steps, weighted by episode count. The action-only policy takes 4 updates per step through step~41, then 16. The plan-generating policy takes 16 throughout.}
\label{fig:handover_rl}
\end{figure}

On the official Easy test for block handover, fine-tuning with a binary task reward raises success from 64\% to 92\% for the action-only policy and from 62\% to 88\% for the policy with plans (Table~\ref{tab:handover_official}). Each policy starts from its own supervised fine-tuning (SFT) checkpoint trained on clean demonstrations across 50 tasks. GRPO scores the sampled action chunk alone or jointly with its plan (Eq.~\eqref{eq:policy_ratio}). Smoothed training success first reaches 90\% around RL step~100 with language plans and around step~210 with actions alone (Fig.~\ref{fig:handover_rl}). The plan-generating run reaches this threshold in fewer collection rounds, with more optimizer updates per round early in training.

\begin{table}[htbp]
\centering
\caption{\textbf{Block handover with and without language plans.} Success under the official Easy test protocol~\cite{chen2025robotwin2}.}
\label{tab:handover_official}
\small
\begin{tabular}{@{}lrr@{}}
\toprule
Policy & SFT & After GRPO \\
\midrule
Without a plan & 64\% & \textbf{92\%} \\
With a plan    & 62\% & \textbf{88\%} \\
\bottomrule
\end{tabular}
\end{table}

\subsection{Whole-body control}
\label{sec:whole_body_results}

\begin{figure*}[t]
\centering
\input{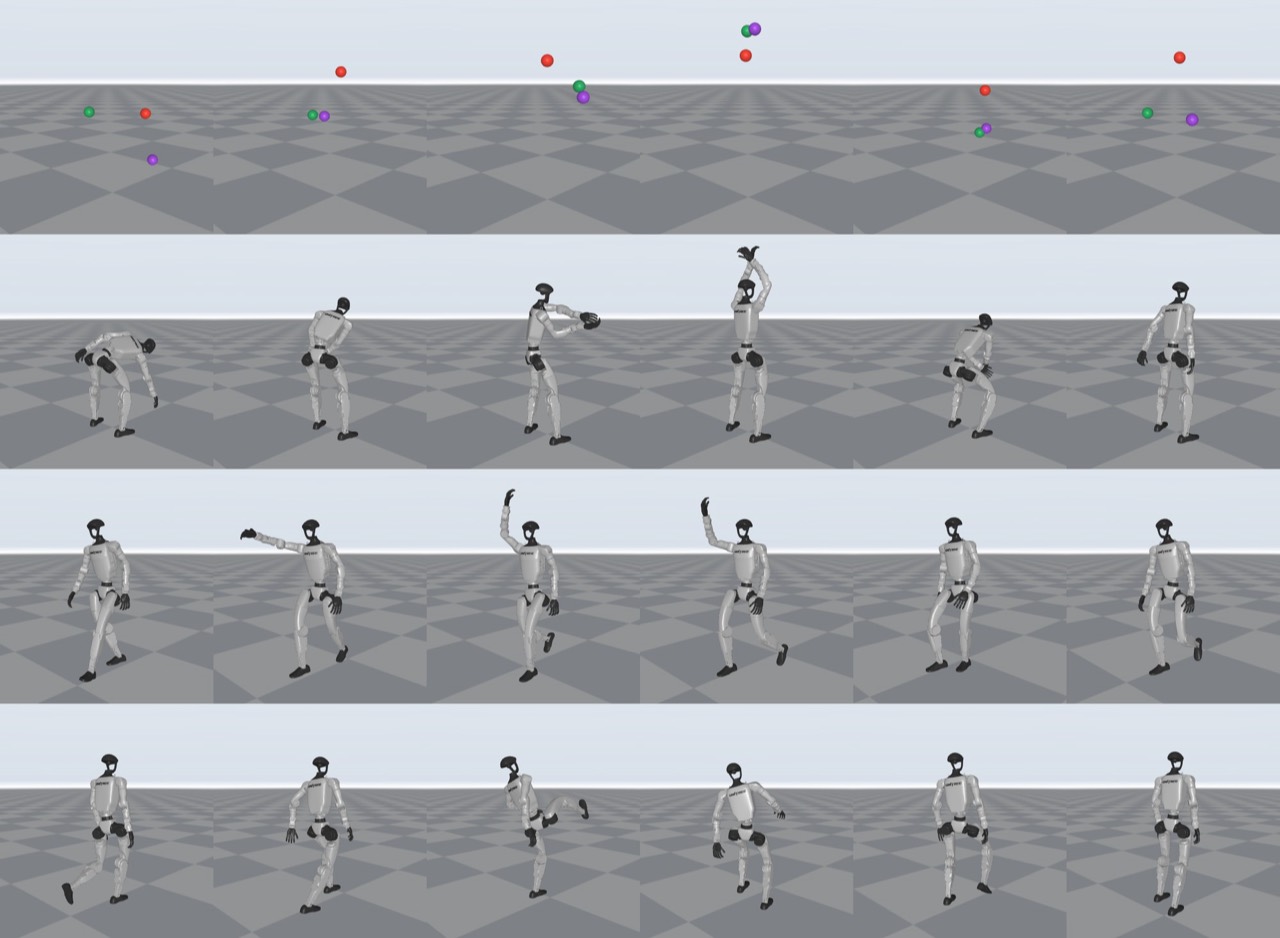}
\caption{\textbf{Physically simulated Unitree G1 rollouts.} Time runs left to right. All motions are closed-loop rollouts in MuJoCo physics: the policy outputs joint position targets at 50\,Hz, tracked by PD control at 200\,Hz, with no external root forces. \textbf{(a)} Three-point tracking: the head and wrist targets (top) and the resulting G1 pose at the same instants (bottom). \textbf{(b)} Each row follows the text instruction at left. The last row shows the instructed kick, with no object rendered.}
\label{fig:g1_rollouts}
\end{figure*}

For both G1 tasks (Fig.~\ref{fig:g1_rollouts}), we collect action demonstrations by running the SuperMimic tracker~\cite{liao2026supermimic} on BONES-SEED reference motions~\cite{bonesseed}. The learned policies use proprioception and either head and wrist targets or a language instruction to predict 16 steps of position targets for all 29 joints. Every 20\,ms of simulated time, the policy sends the first target to a fixed 200\,Hz PD controller and replans from new observations.

\vspace{-8pt}\paragraph{Three-point tracking.} We use 512 reference motions from our demonstrations as tracking targets. The mean position error across the head and wrists is 6.9\,cm in world coordinates and 2.9\,cm after aligning the pelvis position and heading. The policy falls on two clips (0.4\%) and an MLP baseline on 195 (38.1\%). Errors use frames before termination and weight clips equally (see Supplemental Sec.~C and Table~\ref{tab:supp_g1_tracking} for the evaluation protocol).

\vspace{-8pt}\paragraph{Text-to-action.} Given a short caption encoded by Qwen3~\cite{qwen32025}, the policy issues joint commands from the observed proprioceptive history throughout the rollout. Of 250 clips, 200 clip--caption pairs appeared in training and 50 have held-out motion names. On the latter, a blinded vision--language judge rates 66/100 full-flow rollouts at guidance scale 3 and 37/50 reference motions as fulfilling the instruction (see Supplemental Sec.~C and Table~\ref{tab:supp_g1_tracking}). Table~\ref{tab:supp_g1_text} covers all clips.

\subsection{Ablations and efficiency}
\label{sec:ablations}

\paragraph{Which flow design choices matter on LIBERO?}
Disabling score denoising on the same checkpoint lowers average success from 98.35\% to 96.45\%. The largest drop is on Goal (98.4\% to 94.4\%). We also retrain the model with observation prefixes in every flow block. Success falls to 97.15\%, compared with 98.35\% when only the deep block reads the prefix. At the same all-block placement, replacing prefix conditioning with adaptive layer normalization~\cite{Peebles_2023_ICCV} yields 92.85\%. Supplemental Table~\ref{tab:supp_abl} gives per-suite results and a breakdown of the 74.10\,ms per ten-step chunk for the deep-prefix policy on an RTX 4080 SUPER.

\begin{table}[t]
\centering
\caption{\textbf{G1 text-to-action in closed loop.} Each policy row uses 250 clips and two seeds at one classifier-free guidance scale (CFG). R@1 measures how often TMR~\cite{petrovich2023tmr} retrieves the instruction from 32 captions (chance 3.1\%). A blinded VLM judges instruction completion.}
\label{tab:g1_decoder}
\small
\setlength{\tabcolsep}{2pt}
\begin{tabular*}{\linewidth}{@{\extracolsep{\fill}}lrrrr@{}}
\toprule
Decoder & CFG & Falls, $n$ (\%) & R@1 (\%) & VLM yes (\%) \\
\midrule
Reference motion & --- & --- & 31.5 & 70.8 \\
\midrule
Full flow & 2 & 6 (1.2) & 25.8 & 60.4 \\
         & 3 & 8 (1.6) & 27.2 & 62.8 \\
Distilled ($w=1$) & 2 & 14 (2.8) & 20.6 & 53.8 \\
                  & 3 & 16 (3.2) & 21.8 & 57.6 \\
\bottomrule
\end{tabular*}
\end{table}

\vspace{-8pt}\paragraph{How quickly can the G1 replan?}
The distilled decoder needs only two of the 16 latents to issue the first command. At guidance scale 3, distillation lowers VLM-rated completion from 62.8\% to 57.6\% and increases falls from 8 to 16 in 500 FP32 rollouts (Table~\ref{tab:g1_decoder}). We separately time the BF16 deployment implementation on an NVIDIA L40S. At guidance scale 1, the median replan takes 68.2\,ms with full decoding and score denoising, or 6.3\,ms with distillation. At scales 2 and 3, median BF16 model inference takes 7.0\,ms per replan against a 20\,ms simulated control period. This timing excludes observation transfer and simulation.

\section{Related Work}
\label{sec:related_work}

\paragraph{Generative models for robot actions.}
ACT~\cite{zhao2023act} uses a conditional variational autoencoder to capture variation across bimanual demonstrations. VQ-BeT~\cite{lee2024vqbet} learns discrete codes for continuous action sequences and predicts those codes from observations.
Diffusion Policy~\cite{chi2023diffusionpolicy} samples an entire sequence by denoising, so each sample can follow one of several strategies.
The robot executes a prefix and replans with fresh observations. Consistency Policy~\cite{prasad2024consistency} reduces the cost of replanning by distilling the denoising process into a few steps.
Within vision--language--action models, $\pi_0$~\cite{black2024pi0} generates continuous chunks with a flow-matching expert, and NinA~\cite{tarasov2025nina} uses a normalizing-flow decoder to sample actions in one pass.
NF-P~\cite{nfp} also exploits the density of a bimanual action sequence to rank or refine candidate motions. We fit a density on noisy actions and use its score for a single denoising step.

\paragraph{From language plans to robot actions.}
In agentic robotics, SayCan~\cite{ichter2023saycan} selects skills by scoring their relevance to the instruction and feasibility in the scene.
Code as Policies~\cite{liang2023codeaspolicies} lets a language model compose perception and control primitives into executable programs.
ECoT~\cite{zawalski2025ecot} generates text describing subtasks, scene features, and intended movements before predicting action tokens. $\pi_{0.5}$~\cite{black2025pi05} predicts the next subtask in words and conditions its flow-matching action expert on that prediction.
In \modelname{}, the same autoregressive backbone can state a new subtask and then generate its continuous action.

\vspace{-8pt}\paragraph{Reinforcement learning for robot policies.}
For flow-matching policies, FPO~\cite{mcallister2026fpo} constructs a surrogate policy ratio from the flow-matching loss. DeepThinkVLA~\cite{yin2026deepthinkvla} uses task rewards to update both reasoning and discrete action tokens.
Normalizing flows support likelihood-based updates~\cite{nfcontrol}, which SERNF~\cite{sernf} combines with a chunk-level critic.
In concurrent work, RoMAN-Flow~\cite{romanflow} trains an autoregressive flow on offline actions weighted by their estimated advantages.
We use binary rewards from new rollouts for GRPO~\cite{shao2024deepseekmath}. Scoring the optional plan and the pre-denoising action chunk under the pre-update and current policies gives one likelihood ratio for both outputs.

\section{Conclusion}
\label{sec:conclusion}
Across manipulation and simulated whole-body control, \modelname{} models a robot's next movement as a distribution over continuous action sequences using an autoregressive normalizing flow.
It gives each sampled sequence an exact likelihood, linking imitation from demonstrations to reinforcement learning from task outcomes.
With a vision--language backbone, the policy can choose a subtask in words and generate the commands to carry it out.
Their joint likelihood lets a single task reward guide both the choice of subtask and its execution.



\bibliographystyle{plainnat}
\bibliography{main}

@misc{lee2025molmoact,
  title = {{MolmoAct}: Action Reasoning Models that can Reason in Space},
  author = {Lee, Jason and Duan, Jiafei and Fang, Haoquan and Deng, Yuquan and Liu, Shuo and Li, Boyang and Fang, Bohan and Zhang, Jieyu and Wang, Yi Ru and Lee, Sangho and Han, Winson and Pumacay, Wilbert and Wu, Angelica and Hendrix, Rose and Farley, Karen and VanderBilt, Eli and Farhadi, Ali and Fox, Dieter and Krishna, Ranjay},
  year = {2025},
  eprint = {2508.07917},
  archivePrefix = {arXiv},
  url = {https://arxiv.org/abs/2508.07917}
}

@misc{zhao2025cotvla,
  title = {{CoT-VLA}: Visual Chain-of-Thought Reasoning for Vision-Language-Action Models},
  author = {Zhao, Qingqing and Lu, Yao and Kim, Moo Jin and Fu, Zipeng and Zhang, Zhuoyang and Wu, Yecheng and Li, Zhaoshuo and Ma, Qianli and Han, Song and Finn, Chelsea and Handa, Ankur and Liu, Ming-Yu and Xiang, Donglai and Wetzstein, Gordon and Lin, Tsung-Yi},
  year = {2025},
  eprint = {2503.22020},
  archivePrefix = {arXiv},
  url = {https://arxiv.org/abs/2503.22020}
}

@misc{wang2025unifiedvla,
  title = {Unified Vision-Language-Action Model},
  author = {Wang, Yuqi and Li, Xinghang and Wang, Wenxuan and Zhang, Junbo and Li, Yingyan and Chen, Yuntao and Wang, Xinlong and Zhang, Zhaoxiang},
  year = {2025},
  eprint = {2506.19850},
  archivePrefix = {arXiv},
  url = {https://arxiv.org/abs/2506.19850}
}

@misc{zheng2025uniact,
  title = {Universal Actions for Enhanced Embodied Foundation Models},
  author = {Zheng, Jinliang and Li, Jianxiong and Liu, Dongxiu and Zheng, Yinan and Wang, Zhihao and Ou, Zhonghong and Liu, Yu and Liu, Jingjing and Zhang, Ya-Qin and Zhan, Xianyuan},
  year = {2025},
  eprint = {2501.10105},
  archivePrefix = {arXiv},
  url = {https://arxiv.org/abs/2501.10105}
}

@misc{brohan2023rt2,
  title = {{RT-2}: Vision-Language-Action Models Transfer Web Knowledge to Robotic Control},
  author = {Brohan, Anthony and Brown, Noah and Carbajal, Justice and Chebotar, Yevgen and Chen, Xi and Choromanski, Krzysztof and Ding, Tianli and Driess, Danny and Dubey, Avinava and Finn, Chelsea and Florence, Pete and Fu, Chuyuan and Gonzalez Arenas, Montse and Gopalakrishnan, Keerthana and Han, Kehang and Hausman, Karol and Herzog, Alexander and Hsu, Jasmine and Ichter, Brian and Irpan, Alex and Joshi, Nikhil and Julian, Ryan and Kalashnikov, Dmitry and Kuang, Yuheng and Leal, Isabel and Lee, Lisa and Lee, Tsang-Wei Edward and Levine, Sergey and Lu, Yao and Michalewski, Henryk and Mordatch, Igor and Pertsch, Karl and Rao, Kanishka and Reymann, Krista and Ryoo, Michael and Salazar, Grecia and Sanketi, Pannag and Sermanet, Pierre and Singh, Jaspiar and Singh, Anikait and Soricut, Radu and Tran, Huong and Vanhoucke, Vincent and Vuong, Quan and Wahid, Ayzaan and Welker, Stefan and Wohlhart, Paul and Wu, Jialin and Xia, Fei and Xiao, Ted and Xu, Peng and Xu, Sichun and Yu, Tianhe and Zitkovich, Brianna},
  year = {2023},
  eprint = {2307.15818},
  archivePrefix = {arXiv},
  primaryClass = {cs.RO},
  url = {https://arxiv.org/abs/2307.15818}
}

@misc{kim2024openvla,
  title = {{OpenVLA}: An Open-Source Vision-Language-Action Model},
  author = {Kim, Moo Jin and Pertsch, Karl and Karamcheti, Siddharth and Xiao, Ted and Balakrishna, Ashwin and Nair, Suraj and Rafailov, Rafael and Foster, Ethan and Lam, Grace and Sanketi, Pannag and Vuong, Quan and Kollar, Thomas and Burchfiel, Benjamin and Tedrake, Russ and Sadigh, Dorsa and Levine, Sergey and Liang, Percy and Finn, Chelsea},
  year = {2024},
  eprint = {2406.09246},
  archivePrefix = {arXiv},
  primaryClass = {cs.RO},
  url = {https://arxiv.org/abs/2406.09246}
}

@inproceedings{kim2025oft,
  title = {Fine-Tuning Vision-Language-Action Models: Optimizing Speed and Success},
  author = {Kim, Moo Jin and Finn, Chelsea and Liang, Percy},
  booktitle = {Robotics: Science and Systems},
  year = {2025},
  url = {https://arxiv.org/abs/2502.19645}
}

@inproceedings{chi2023diffusionpolicy,
  title = {Diffusion Policy: Visuomotor Policy Learning via Action Diffusion},
  author = {Chi, Cheng and Feng, Siyuan and Du, Yilun and Xu, Zhenjia and Cousineau, Eric and Burchfiel, Benjamin and Song, Shuran},
  booktitle = {Robotics: Science and Systems},
  year = {2023},
  url = {https://arxiv.org/abs/2303.04137v4}
}

@misc{black2024pi0,
  title = {{$\pi_0$}: A Vision-Language-Action Flow Model for General Robot Control},
  author = {Black, Kevin and Brown, Noah and Driess, Danny and Esmail, Adnan and Equi, Michael and Finn, Chelsea and Fusai, Niccolo and Groom, Lachy and Hausman, Karol and Ichter, Brian and Jakubczak, Szymon and Jones, Tim and Ke, Liyiming and Levine, Sergey and Li-Bell, Adrian and Mothukuri, Mohith and Nair, Suraj and Pertsch, Karl and Shi, Lucy Xiaoyang and Tanner, James and Vuong, Quan and Walling, Anna and Wang, Haohuan and Zhilinsky, Ury},
  year = {2024},
  eprint = {2410.24164},
  archivePrefix = {arXiv},
  primaryClass = {cs.LG},
  url = {https://arxiv.org/abs/2410.24164}
}

@misc{nvidia2025gr00tn1,
  title = {{GR00T N1}: An Open Foundation Model for Generalist Humanoid Robots},
  author = {{NVIDIA} and Johan Bjorck and Fernando Casta{\~n}eda and Nikita Cherniadev and Xingye Da and Runyu Ding and Linxi ``Jim'' Fan and Yu Fang and Dieter Fox and Fengyuan Hu and Spencer Huang and Joel Jang and Zhenyu Jiang and Jan Kautz and Kaushil Kundalia and Lawrence Lao and Zhiqi Li and Zongyu Lin and Kevin Lin and Guilin Liu and Edith Llontop and Loic Magne and Ajay Mandlekar and Avnish Narayan and Soroush Nasiriany and Scott Reed and You Liang Tan and Guanzhi Wang and Zu Wang and Jing Wang and Qi Wang and Jiannan Xiang and Yuqi Xie and Yinzhen Xu and Zhenjia Xu and Seonghyeon Ye and Zhiding Yu and Ao Zhang and Hao Zhang and Yizhou Zhao and Ruijie Zheng and Yuke Zhu},
  year = {2025},
  eprint = {2503.14734},
  archivePrefix = {arXiv},
  primaryClass = {cs.RO},
  url = {https://arxiv.org/abs/2503.14734}
}

@misc{shukor2025smolvla,
  title = {{SmolVLA}: A Vision-Language-Action Model for Affordable and Efficient Robotics},
  author = {Shukor, Mustafa and Aubakirova, Dana and Capuano, Francesco and Kooijmans, Pepijn and Palma, Steven and Zouitine, Adil and Aractingi, Michel and Pascal, Caroline and Russi, Martino and Marafioti, Andres and Alibert, Simon and Cord, Matthieu and Wolf, Thomas and Cadene, Remi},
  year = {2025},
  eprint = {2506.01844},
  archivePrefix = {arXiv},
  primaryClass = {cs.LG},
  url = {https://arxiv.org/abs/2506.01844}
}

@misc{lipman2022flowmatching,
  title = {Flow Matching for Generative Modeling},
  author = {Lipman, Yaron and Chen, Ricky T. Q. and Ben-Hamu, Heli and Nickel, Maximilian and Le, Matt},
  year = {2022},
  eprint = {2210.02747},
  archivePrefix = {arXiv},
  primaryClass = {cs.LG},
  url = {https://arxiv.org/abs/2210.02747}
}

@misc{tarasov2025nina,
  title = {{NinA}: Normalizing Flows in Action. Training {VLA} Models with Normalizing Flows},
  author = {Tarasov, Denis and Nikulin, Alexander and Zisman, Ilya and Klepach, Albina and Lyubaykin, Nikita and Polubarov, Andrei and Derevyagin, Alexander and Kurenkov, Vladislav},
  year = {2025},
  eprint = {2508.16845},
  archivePrefix = {arXiv},
  primaryClass = {cs.CV},
  url = {https://arxiv.org/abs/2508.16845}
}

@misc{liu2023libero,
  title = {{LIBERO}: Benchmarking Knowledge Transfer for Lifelong Robot Learning},
  author = {Liu, Bo and Zhu, Yifeng and Gao, Chongkai and Feng, Yihao and Liu, Qiang and Zhu, Yuke and Stone, Peter},
  year = {2023},
  eprint = {2306.03310},
  archivePrefix = {arXiv},
  primaryClass = {cs.AI},
  url = {https://arxiv.org/abs/2306.03310}
}

@inproceedings{fei2025liberoplus,
  title = {{LIBERO-Plus}: A Progressive Robustness Benchmark for Visual-Language-Action Models},
  author = {Fei, Senyu and Wang, Siyin and Shi, Junhao and Dai, Zihao and Cai, Jikun and Qian, Pengfang and Ji, Li and He, Xinzhe and Zhang, Shiduo and Fei, Zhaoye and Fu, Jinlan and Gong, Jingjing and Qiu, Xipeng},
  booktitle = {Proceedings of the IEEE/CVF Conference on Computer Vision and Pattern Recognition},
  year = {2026},
  pages = {38574--38583},
  url = {https://openaccess.thecvf.com/content/CVPR2026/html/Fei_LIBERO-Plus_A_Progressive_Robustness_Benchmark_for_Visual-Language-Action_Models_CVPR_2026_paper.html}
}

@article{kingma2016improved,
  title = {Improved variational inference with inverse autoregressive flow},
  author = {Kingma, Durk P and Salimans, Tim and Jozefowicz, Rafal and Chen, Xi and Sutskever, Ilya and Welling, Max},
  journal = {Advances in Neural Information Processing Systems},
  volume = {29},
  year = {2016}
}

@article{dinh2016density,
  title = {Density estimation using {Real NVP}},
  author = {Dinh, Laurent and Sohl-Dickstein, Jascha and Bengio, Samy},
  journal = {arXiv preprint arXiv:1605.08803},
  year = {2016}
}

@inproceedings{papamakarios2017maf,
  title = {Masked Autoregressive Flow for Density Estimation},
  author = {Papamakarios, George and Pavlakou, Theo and Murray, Iain},
  booktitle = {Advances in Neural Information Processing Systems},
  volume = {30},
  year = {2017},
  url = {https://papers.nips.cc/paper/6828-masked-autoregressive-flow-for-density-estimation}
}

@inproceedings{zhai2025tarflow,
  title = {Normalizing Flows are Capable Generative Models},
  author = {Zhai, Shuangfei and Zhang, Ruixiang and Nakkiran, Preetum and Berthelot, David and Gu, Jiatao and Zheng, Huangjie and Chen, Tianrong and Bautista, Miguel {\'A}ngel and Jaitly, Navdeep and Susskind, Joshua M.},
  booktitle = {Proceedings of the 42nd International Conference on Machine Learning},
  series = {Proceedings of Machine Learning Research},
  volume = {267},
  pages = {74348--74369},
  publisher = {PMLR},
  year = {2025},
  url = {https://proceedings.mlr.press/v267/zhai25d.html}
}

@misc{gu2025starflow,
  title = {{STARFlow}: Scaling Latent Normalizing Flows for High-resolution Image Synthesis},
  author = {Gu, Jiatao and Chen, Tianrong and Berthelot, David and Zheng, Huangjie and Wang, Yuyang and Zhang, Ruixiang and Dinh, Laurent and Bautista, Miguel Angel and Susskind, Josh and Zhai, Shuangfei},
  year = {2025},
  eprint = {2506.06276},
  archivePrefix = {arXiv},
  primaryClass = {cs.CV},
  url = {https://arxiv.org/abs/2506.06276}
}

@article{gu2025starflowv,
  title = {{STARFlow-V}: End-to-End Video Generative Modeling with Normalizing Flows},
  author = {Gu, Jiatao and Shen, Ying and Chen, Tianrong and Dinh, Laurent and Wang, Yuyang and Bautista, Miguel Angel and Berthelot, David and Susskind, Josh and Zhai, Shuangfei},
  journal = {arXiv preprint arXiv:2511.20462},
  year = {2025}
}

@article{shen2026starflow2,
  title = {{STARFlow2}: Bridging Language Models and Normalizing Flows for Unified Multimodal Generation},
  author = {Shen, Ying and Chen, Tianrong and Gao, Yuan and Zhang, Yizhe and Wang, Yuyang and Bautista, Miguel {\'A}ngel and Zhai, Shuangfei and Susskind, Joshua M and Gu, Jiatao},
  journal = {arXiv preprint arXiv:2605.08029},
  year = {2026}
}

@misc{marafioti2025smolvlm,
  title = {{SmolVLM}: Redefining small and efficient multimodal models},
  author = {Marafioti, Andr{\'e}s and Zohar, Orr and Farr{\'e}, Miquel and Noyan, Merve and Bakouch, Elie and Cuenca, Pedro and Zakka, Cyril and Ben Allal, Loubna and Lozhkov, Anton and Tazi, Nouamane and Srivastav, Vaibhav and Lochner, Joshua and Larcher, Hugo and Morlon, Mathieu and Tunstall, Lewis and von Werra, Leandro and Wolf, Thomas},
  year = {2025},
  eprint = {2504.05299},
  archivePrefix = {arXiv},
  primaryClass = {cs.CV},
  url = {https://arxiv.org/abs/2504.05299}
}

@misc{su2021roformer,
  title = {{RoFormer}: Enhanced Transformer with Rotary Position Embedding},
  author = {Su, Jianlin and Lu, Yu and Pan, Shengfeng and Murtadha, Ahmed and Wen, Bo and Liu, Yunfeng},
  year = {2021},
  eprint = {2104.09864},
  archivePrefix = {arXiv},
  primaryClass = {cs.CL},
  url = {https://arxiv.org/abs/2104.09864}
}

@article{loaiza2022manifold,
  title = {Diagnosing and Fixing Manifold Overfitting in Deep Generative Models},
  author = {Loaiza-Ganem, Gabriel and Ross, Brendan Leigh and Cresswell, Jesse C. and Caterini, Anthony L.},
  journal = {Transactions on Machine Learning Research},
  year = {2022},
  url = {https://arxiv.org/abs/2204.07172}
}

@article{efron2011tweedie,
  title = {Tweedie's Formula and Selection Bias},
  author = {Efron, Bradley},
  journal = {Journal of the American Statistical Association},
  volume = {106},
  number = {496},
  pages = {1602--1614},
  year = {2011},
  doi = {10.1198/jasa.2011.tm11181}
}

@misc{bu2025univla,
  title = {{UniVLA}: Learning to Act Anywhere with Task-centric Latent Actions},
  author = {Bu, Qingwen and Yang, Yanting and Cai, Jisong and Gao, Shenyuan and Ren, Guanghui and Yao, Maoqing and Luo, Ping and Li, Hongyang},
  year = {2025},
  eprint = {2505.06111},
  archivePrefix = {arXiv},
  url = {https://arxiv.org/abs/2505.06111}
}

@misc{black2025pi05,
  title = {{$\pi_{0.5}$}: A Vision-Language-Action Model with Open-World Generalization},
  author = {{Physical Intelligence} and Black, Kevin and Brown, Noah and Darpinian, James and Dhabalia, Karan and Driess, Danny and Esmail, Adnan and Equi, Michael and Finn, Chelsea and Fusai, Niccolo and Galliker, Manuel Y. and Ghosh, Dibya and Groom, Lachy and Hausman, Karol and Ichter, Brian and Jakubczak, Szymon and Jones, Tim and Ke, Liyiming and LeBlanc, Devin and Levine, Sergey and Li-Bell, Adrian and Mothukuri, Mohith and Nair, Suraj and Pertsch, Karl and Ren, Allen Z. and Shi, Lucy Xiaoyang and Smith, Laura and Springenberg, Jost Tobias and Stachowicz, Kyle and Tanner, James and Vuong, Quan and Walke, Homer and Walling, Anna and Wang, Haohuan and Yu, Lili and Zhilinsky, Ury},
  year = {2025},
  eprint = {2504.16054},
  archivePrefix = {arXiv},
  url = {https://arxiv.org/abs/2504.16054}
}

@misc{hung2025nora,
  title = {{NORA}: A Small Open-Sourced Generalist Vision Language Action Model for Embodied Tasks},
  author = {Hung, Chia-Yu and Sun, Qi and Hong, Pengfei and Zadeh, Amir and Li, Chuan and Tan, U-Xuan and Majumder, Navonil and Poria, Soujanya},
  year = {2025},
  eprint = {2504.19854},
  archivePrefix = {arXiv},
  url = {https://arxiv.org/abs/2504.19854}
}

@misc{cen2025worldvla,
  title = {{WorldVLA}: Towards Autoregressive Action World Model},
  author = {Cen, Jun and Yu, Chaohui and Yuan, Hangjie and Jiang, Yuming and Huang, Siteng and Guo, Jiayan and Li, Xin and Song, Yibing and Luo, Hao and Wang, Fan and Zhao, Deli and Chen, Hao},
  year = {2025},
  eprint = {2506.21539},
  archivePrefix = {arXiv},
  url = {https://arxiv.org/abs/2506.21539}
}

@misc{pertsch2025fast,
  title = {{FAST}: Efficient Action Tokenization for Vision-Language-Action Models},
  author = {Pertsch, Karl and Stachowicz, Kyle and Ichter, Brian and Driess, Danny and Nair, Suraj and Vuong, Quan and Mees, Oier and Finn, Chelsea and Levine, Sergey},
  year = {2025},
  eprint = {2501.09747},
  archivePrefix = {arXiv},
  url = {https://arxiv.org/abs/2501.09747}
}

@misc{tan2025riptvla,
  title = {Interactive Post-Training for Vision-Language-Action Models},
  author = {Tan, Shuhan and Dou, Kairan and Zhao, Yue and Kr{\"a}henb{\"u}hl, Philipp},
  year = {2025},
  eprint = {2505.17016},
  archivePrefix = {arXiv},
  url = {https://arxiv.org/abs/2505.17016}
}

@InProceedings{Peebles_2023_ICCV,
  author = {Peebles, William and Xie, Saining},
  title = {Scalable Diffusion Models with Transformers},
  booktitle = {Proceedings of the IEEE/CVF International Conference on Computer Vision (ICCV)},
  month = {October},
  year = {2023},
  pages = {4195--4205}
}

@misc{romanflow,
  title={RoMAN-Flow: Taming Autoregressive Normalizing Flows for Offline Reinforcement Learning in Robotic Manipulation}, 
      author={Shaoxuan Wang and Guangting Zheng and Rui Huang and Zhipeng Tang and Sha Zhang and Jiajun Deng and Yanyong Zhang},
      year={2026},
      eprint={2608.20208},
      archivePrefix={arXiv},
      primaryClass={cs.CV},
      url={https://arxiv.org/abs/2608.20208}, 
}

@misc{nfcontrol,
  title={Normalizing Flows are Capable Models for Continuous Control}, 
      author={Raj Ghugare and Benjamin Eysenbach},
      year={2026},
      eprint={2505.23527},
      archivePrefix={arXiv},
      primaryClass={cs.LG},
      url={https://arxiv.org/abs/2505.23527}, 
}

@misc{nfp,
  title         = {Normalizing Flows are Capable Models for Bi-manual Visuomotor Policy},
  author        = {Jialong Li and Simon Kristoffersson Lind and Wenrui Xie and Maj Stenmark and Volker Kr{"u}ger},
  year          = {2025},
  eprint        = {2509.21073},
  archivePrefix = {arXiv}
}

@misc{sernf,
  title={SERNF: Sample-Efficient Real-World Dexterous Policy Fine-Tuning via Action-Chunked Critics and Normalizing Flows}, 
      author={Chenyu Yang and Denis Tarasov and Davide Liconti and Romain Guntz and Hehui Zheng and Robert K. Katzschmann},
      year={2026},
      eprint={2602.09580},
      archivePrefix={arXiv},
      primaryClass={cs.RO},
      url={https://arxiv.org/abs/2602.09580}, 
}

@inproceedings{ichter2023saycan,
  title = {Do As I Can, Not As I Say: Grounding Language in Robotic Affordances},
  author = {Ichter, Brian and Brohan, Anthony and Chebotar, Yevgen and Finn, Chelsea and Hausman, Karol and Herzog, Alexander and Ho, Daniel and Ibarz, Julian and Irpan, Alex and Jang, Eric and Julian, Ryan and Kalashnikov, Dmitry and Levine, Sergey and Lu, Yao and Parada, Carolina and Rao, Kanishka and Sermanet, Pierre and Toshev, Alexander T and Vanhoucke, Vincent and Xia, Fei and Xiao, Ted and Xu, Peng and Yan, Mengyuan and Brown, Noah and Ahn, Michael and Cortes, Omar and Sievers, Nicolas and Tan, Clayton and Xu, Sichun and Reyes, Diego and Rettinghouse, Jarek and Quiambao, Jornell and Pastor, Peter and Luu, Linda and Lee, Kuang-Huei and Kuang, Yuheng and Jesmonth, Sally and Joshi, Nikhil J. and Jeffrey, Kyle and Ruano, Rosario Jauregui and Hsu, Jasmine and Gopalakrishnan, Keerthana and David, Byron and Zeng, Andy and Fu, Chuyuan Kelly},
  booktitle = {Proceedings of the 6th Conference on Robot Learning},
  pages = {287--318},
  year = {2023},
  url = {https://proceedings.mlr.press/v205/ichter23a.html}
}

@inproceedings{liang2023codeaspolicies,
  title = {Code as Policies: Language Model Programs for Embodied Control},
  author = {Liang, Jacky and Huang, Wenlong and Xia, Fei and Xu, Peng and Hausman, Karol and Ichter, Brian and Florence, Pete and Zeng, Andy},
  booktitle = {2023 IEEE International Conference on Robotics and Automation (ICRA)},
  pages = {9493--9500},
  year = {2023},
  doi = {10.1109/icra48891.2023.10160591},
  url = {https://doi.org/10.1109/icra48891.2023.10160591}
}

@article{intelligence2026pi07,
  title = {{$\pi_{0.7}$}: A Steerable Generalist Robotic Foundation Model with Emergent Capabilities},
  author = {{Physical Intelligence} and Bo Ai and Ali Amin and Raichelle Aniceto and Ashwin Balakrishna and Greg Balke and Kevin Black and George Bokinsky and Shihao Cao and Thomas Charbonnier and Vedant Choudhary and Foster Collins and Ken Conley and Grace Connors and James Darpinian and Karan Dhabalia and Maitrayee Dhaka and Jared DiCarlo and Danny Driess and Michael Equi and Adnan Esmail and Yunhao Fang and Chelsea Finn and Catherine Glossop and Thomas Godden and Ivan Goryachev and Lachlan Groom and Haroun Habeeb and Hunter Hancock and Karol Hausman and Gashon Hussein and Victor Hwang and Brian Ichter and Connor Jacobsen and Szymon Jakubczak and Rowan Jen and Tim Jones and Gregg Kammerer and Ben Katz and Liyiming Ke and Mairbek Khadikov and Chandra Kuchi and Marinda Lamb and Devin LeBlanc and Brendon LeCount and Sergey Levine and Xinyu Li and Adrian Li-Bell and Vladislav Lialin and Zhonglin Liang and Wallace Lim and Yao Lu and Enyu Luo and Vishnu Mano and Nandan Marwaha and Aikys Mongush and Liam Murphy and Suraj Nair and Tyler Patterson and Karl Pertsch and Allen Z. Ren and Gavin Schelske and Charvi Sharma and Baifeng Shi and Lucy Xiaoyang Shi and Laura Smith and Jost Tobias Springenberg and Kyle Stachowicz and Will Stoeckle and Jiaming Tang and Jimmy Tanner and Shalom Tekeste and Marcel Torne and Kyle Vedder and Quan Vuong and Anna Walling and Haohuan Wang and Jason Wang and XuDong Wang and Chris Whalen and Samuel Whitmore and Blake Williams and Charles Xu and Sukwon Yoo and Lili Yu and Wuming Zhang and Zhuoyang Zhang and Ury Zhilinsky},
  journal = {arXiv preprint arXiv:2604.15483},
  year = {2026},
  url = {https://arxiv.org/abs/2604.15483}
}

@article{intelligence2025pi06,
  title = {{$\pi^{*}_{0.6}$}: A {VLA} That Learns From Experience},
  author = {{Physical Intelligence} and Ali Amin and Raichelle Aniceto and Ashwin Balakrishna and Kevin Black and Ken Conley and Grace Connors and James Darpinian and Karan Dhabalia and Jared DiCarlo and Danny Driess and Michael Equi and Adnan Esmail and Yunhao Fang and Chelsea Finn and Catherine Glossop and Thomas Godden and Ivan Goryachev and Lachy Groom and Hunter Hancock and Karol Hausman and Gashon Hussein and Brian Ichter and Szymon Jakubczak and Rowan Jen and Tim Jones and Ben Katz and Liyiming Ke and Chandra Kuchi and Marinda Lamb and Devin LeBlanc and Sergey Levine and Adrian Li-Bell and Yao Lu and Vishnu Mano and Mohith Mothukuri and Suraj Nair and Karl Pertsch and Allen Z. Ren and Charvi Sharma and Lucy Xiaoyang Shi and Laura Smith and Jost Tobias Springenberg and Kyle Stachowicz and Will Stoeckle and Alex Swerdlow and James Tanner and Marcel Torne and Quan Vuong and Anna Walling and Haohuan Wang and Blake Williams and Sukwon Yoo and Lili Yu and Ury Zhilinsky and Zhiyuan Zhou},
  journal = {arXiv preprint arXiv:2511.14759},
  year = {2025},
  url = {https://arxiv.org/abs/2511.14759}
}

@inproceedings{zhang2025tarflowlm,
  title = {Flexible Language Modeling in Continuous Space with Transformer-based Autoregressive Flows},
  author = {Zhang, Ruixiang and Zhai, Shuangfei and Gu, Jiatao and Zhang, Yizhe and Zheng, Huangjie and Chen, Tianrong and Bautista, Miguel Angel and Susskind, Joshua and Jaitly, Navdeep},
  booktitle = {Advances in Neural Information Processing Systems},
  pages = {173273--173323},
  year = {2025},
  url = {https://proceedings.neurips.cc/paper_files/paper/2025/file/fd1a32f1117b8e623d2d9337797b5c6c-Paper-Conference.pdf}
}

@article{tu2026nfcot,
  title = {Latent Reasoning with Normalizing Flows},
  author = {Guancheng Tu and Xiangjun Fu and Suhao Yu and Yao Tang and Haoqiang Kang and Lianhui Qin and Yizhe Zhang and Jiatao Gu},
  journal = {arXiv preprint arXiv:2606.06447},
  year = {2026},
  url = {https://arxiv.org/abs/2606.06447}
}

@inproceedings{zhou2025transfusion,
  title = {{Transfusion}: Predict the Next Token and Diffuse Images with One Multi-Modal Model},
  author = {Zhou, Chunting and Yu, Lili and Babu, Arun and Tirumala, Kushal and Yasunaga, Michihiro and Shamis, Leonid and Kahn, Jacob and Ma, Xuezhe and Zettlemoyer, Luke and Levy, Omer},
  booktitle = {International Conference on Learning Representations},
  pages = {6446--6469},
  year = {2025},
  url = {https://proceedings.iclr.cc/paper_files/paper/2025/file/12678c3948153f4bc391f51e2082bd6e-Paper-Conference.pdf}
}

@article{shao2024deepseekmath,
  title = {{DeepSeekMath}: Pushing the Limits of Mathematical Reasoning in Open Language Models},
  author = {Zhihong Shao and Peiyi Wang and Qihao Zhu and Runxin Xu and Junxiao Song and Xiao Bi and Haowei Zhang and Mingchuan Zhang and Y. K. Li and Y. Wu and Daya Guo},
  journal = {arXiv preprint arXiv:2402.03300},
  year = {2024},
  url = {https://arxiv.org/abs/2402.03300}
}

@inproceedings{mcallister2026fpo,
  title = {Flow Matching Policy Gradients},
  author = {McAllister, David and Ge, Songwei and Yi, Brent and Kim, Chung Min and Weber, Ethan and Choi, Hongsuk and Feng, Haiwen and Kanazawa, Angjoo},
  booktitle = {International Conference on Learning Representations},
  pages = {36352--36372},
  year = {2026},
  url = {https://proceedings.iclr.cc/paper_files/paper/2026/file/3d43cc5692bf68944ee7cd31b97d0c11-Paper-Conference.pdf}
}

@article{chen2025robotwin2,
  title = {{RoboTwin} 2.0: A Scalable Data Generator and Benchmark with Strong Domain Randomization for Robust Bimanual Robotic Manipulation},
  author = {Tianxing Chen and Zanxin Chen and Baijun Chen and Zijian Cai and Yibin Liu and Zixuan Li and Qiwei Liang and Xianliang Lin and Yiheng Ge and Zhenyu Gu and Weiliang Deng and Yubin Guo and Tian Nian and Xuanbing Xie and Qiangyu Chen and Kailun Su and Tianling Xu and Guodong Liu and Mengkang Hu and Huan-ang Gao and Kaixuan Wang and Zhixuan Liang and Yusen Qin and Xiaokang Yang and Ping Luo and Yao Mu},
  journal = {arXiv preprint arXiv:2506.18088},
  year = {2025},
  url = {https://arxiv.org/abs/2506.18088}
}

@misc{qwen32025,
  title = {{Qwen3} Technical Report},
  author = {Yang, An and Li, Anfeng and Yang, Baosong and Zhang, Beichen and Hui, Binyuan and Zheng, Bo and Yu, Bowen and Gao, Chang and Huang, Chengen and Lv, Chenxu and Zheng, Chujie and Liu, Dayiheng and Zhou, Fan and Huang, Fei and Hu, Feng and Ge, Hao and Wei, Haoran and Lin, Huan and Tang, Jialong and Yang, Jian and Tu, Jianhong and Zhang, Jianwei and Yang, Jianxin and Yang, Jiaxi and Zhou, Jing and Zhou, Jingren and Lin, Junyang and Dang, Kai and Bao, Keqin and Yang, Kexin and Yu, Le and Deng, Lianghao and Li, Mei and Xue, Mingfeng and Li, Mingze and Zhang, Pei and Wang, Peng and Zhu, Qin and Men, Rui and Gao, Ruize and Liu, Shixuan and Luo, Shuang and Li, Tianhao and Tang, Tianyi and Yin, Wenbiao and Ren, Xingzhang and Wang, Xinyu and Zhang, Xinyu and Ren, Xuancheng and Fan, Yang and Su, Yang and Zhang, Yichang and Zhang, Yinger and Wan, Yu and Liu, Yuqiong and Wang, Zekun and Cui, Zeyu and Zhang, Zhenru and Zhou, Zhipeng and Qiu, Zihan},
  year = {2025},
  eprint = {2505.09388},
  archivePrefix = {arXiv},
  url = {https://arxiv.org/abs/2505.09388}
}

@inproceedings{petrovich2023tmr,
  author = {Mathis Petrovich and Michael J. Black and G{\"u}l Varol},
  title = {{TMR}: Text-to-Motion Retrieval Using Contrastive {3D} Human Motion Synthesis},
  booktitle = {Proceedings of the IEEE/CVF International Conference on Computer Vision},
  pages = {9488--9497},
  year = {2023},
  url = {https://openaccess.thecvf.com/content/ICCV2023/html/Petrovich_TMR_Text-to-Motion_Retrieval_Using_Contrastive_3D_Human_Motion_Synthesis_ICCV_2023_paper.html}
}

@inproceedings{guo2022humanml3d,
  author = {Chuan Guo and Shihao Zou and Xinxin Zuo and Sen Wang and Wei Ji and Xingyu Li and Li Cheng},
  title = {Generating Diverse and Natural {3D} Human Motions From Text},
  booktitle = {Proceedings of the IEEE/CVF Conference on Computer Vision and Pattern Recognition},
  year = {2022},
  url = {https://openaccess.thecvf.com/content/CVPR2022/html/Guo_Generating_Diverse_and_Natural_3D_Human_Motions_From_Text_CVPR_2022_paper.html}
}

@misc{openpiLibero,
  author = {{Physical Intelligence}},
  title = {{openpi}: {LIBERO} Evaluation of the Fine-Tuned {$\pi_{0.5}$} Checkpoint},
  howpublished = {\href{https://github.com/Physical-Intelligence/openpi/blob/2d70d966582e711128ad8358d8dbf23d2cc3d658/examples/libero/README.md\#results}{Official benchmark results}},
  note = {Revision \texttt{2d70d96}},
  year = {2025}
}

@inproceedings{Ze2024DP3,
  author = {Yanjie Ze and Gu Zhang and Kangning Zhang and Chenyuan Hu and Muhan Wang and Huazhe Xu},
  title = {{3D} Diffusion Policy: Generalizable Visuomotor Policy Learning via Simple {3D} Representations},
  booktitle = {Robotics: Science and Systems},
  year = {2024},
  url = {https://arxiv.org/abs/2403.03954}
}

@misc{nvidia2025gr00tn16,
  author = {{NVIDIA}},
  title = {{GR00T-N1.6-3B} Model Card},
  howpublished = {\url{https://huggingface.co/nvidia/GR00T-N1.6-3B}},
  year = {2025}
}

@article{starvla2026,
  author = {{StarVLA Community}},
  title = {{StarVLA}: A Lego-like Codebase for Vision-Language-Action Model Developing},
  journal = {arXiv preprint arXiv:2604.05014},
  year = {2026},
  url = {https://arxiv.org/abs/2604.05014}
}

@article{yang2026beyond,
  author = {Senqiao Yang and Chengyao Wang and Yuxin Chen and Zixuan Wang and Longxiang Tang and Haokun Gui and Jinhui Ye and Changsheng Lu and Xiaoyang Wu and Mingkang Zhu and Pengguang Chen and Shu Liu and Zhuotao Tian and Hengshuang Zhao and Bei Yu and Jiaya Jia},
  title = {Beyond Data Scaling: Representation-Centric Continued Pre-training for Vision-Language-Action Models},
  journal = {arXiv preprint arXiv:2608.27550},
  year = {2026},
  url = {https://arxiv.org/abs/2608.27550}
}

@inproceedings{todorov2012mujoco,
  author = {Emanuel Todorov and Tom Erez and Yuval Tassa},
  title = {{MuJoCo}: A Physics Engine for Model-Based Control},
  booktitle = {IEEE/RSJ International Conference on Intelligent Robots and Systems},
  pages = {5026--5033},
  year = {2012},
  doi = {10.1109/IROS.2012.6386109}
}

@misc{starvlaBenchmarks,
  author = {{starVLA contributors}},
  title = {{starVLA} Simulation Benchmark Results},
  howpublished = {\href{https://github.com/starVLA/starVLA/blob/13d8ad43eb4128554c57227507055ecf9c3a62a2/examples/simBenchmarks/Robotwin/README.md}{RoboTwin 2.0} and \href{https://github.com/starVLA/starVLA/blob/13d8ad43eb4128554c57227507055ecf9c3a62a2/examples/simBenchmarks/Robocasa_tabletop/README.md}{GR-1 Tabletop} evaluation tables},
  note = {Revision \texttt{13d8ad4}},
  year = {2026}
}

@inproceedings{zhao2023act,
  author = {Zhao, Tony Z. and Kumar, Vikash and Levine, Sergey and Finn, Chelsea},
  title = {Learning Fine-Grained Bimanual Manipulation with Low-Cost Hardware},
  booktitle = {Robotics: Science and Systems},
  year = {2023},
  url = {https://www.roboticsproceedings.org/rss19/p016.html}
}

@inproceedings{lee2024vqbet,
  author = {Lee, Seungjae and Wang, Yibin and Etukuru, Haritheja and Kim, H. Jin and Shafiullah, Nur Muhammad Mahi and Pinto, Lerrel},
  title = {Behavior Generation with Latent Actions},
  booktitle = {International Conference on Machine Learning},
  pages = {26991--27008},
  year = {2024},
  url = {https://proceedings.mlr.press/v235/lee24y.html}
}

@inproceedings{prasad2024consistency,
  author = {Prasad, Aaditya and Lin, Kevin and Wu, Jimmy and Zhou, Linqi and Bohg, Jeannette},
  title = {Consistency Policy: Accelerated Visuomotor Policies via Consistency Distillation},
  booktitle = {Robotics: Science and Systems},
  year = {2024},
  url = {https://www.roboticsproceedings.org/rss20/p071.html}
}

@inproceedings{zawalski2025ecot,
  title = {Robotic Control via Embodied Chain-of-Thought Reasoning},
  author = {Zawalski, Micha{\l} and Chen, William and Pertsch, Karl and Mees, Oier and Finn, Chelsea and Levine, Sergey},
  booktitle = {Proceedings of the 8th Conference on Robot Learning},
  volume = {270},
  series = {Proceedings of Machine Learning Research},
  pages = {3157--3181},
  year = {2025},
  url = {https://proceedings.mlr.press/v270/zawalski25a.html}
}

@inproceedings{yin2026deepthinkvla,
  title = {{DeepThinkVLA}: Enhancing Reasoning Capability of Vision-Language-Action Models},
  author = {Yin, Cheng and Lin, Yankai and Xu, Wang and Tam, Sikyuen and Zeng, Xiangrui and Liu, Zhiyuan and Yin, Zhouping},
  booktitle = {Conference on Language Modeling},
  year = {2026},
  url = {https://proceedings.colm.cc/paper_files/paper/2026/hash/9154c470923943f6268a7a9f961f8d66-Abstract-Conference.html}
}

@inproceedings{liao2026supermimic,
  author = {Liao, Qiayuan and Shao, Yiyang and Long, Junfeng and Zakka, Kevin and Horowitz, Roberto and Abbeel, Pieter and Sreenath, Koushil},
  title = {{SuperMimic}: Scaling Humanoid Whole-Body Control with One Differentiable World Model},
  booktitle = {Conference on Robot Learning},
  year = {2026},
  url = {https://supermimic.github.io/}
}

@misc{bonesseed,
  author = {{Bones Studio}},
  title = {{BONES-SEED}: Skeletal Everyday Embodied Dataset},
  howpublished = {\url{https://bones.studio/datasets/seed}},
  year = {2026}
}

@inproceedings{shao2025langwbc,
  author = {Yiyang Shao and Bike Zhang and Qiayuan Liao and Xiaoyu Huang and Yuman Gao and Yufeng Chi and Zhongyu Li and Sophia Shao and Koushil Sreenath},
  title = {{LangWBC}: Language-directed Humanoid Whole-Body Control via End-to-end Learning},
  booktitle = {Robotics: Science and Systems},
  year = {2025},
  doi = {10.15607/RSS.2025.XXI.065}
}

@inproceedings{wang2026sentinel,
  author = {Yuxuan Wang and Haobin Jiang and Shiqing Yao and Ziluo Ding and Zongqing Lu},
  title = {End-to-End Language-Action Model for Humanoid Whole Body Control},
  booktitle = {Proceedings of the IEEE/CVF Conference on Computer Vision and Pattern Recognition},
  pages = {38399--38409},
  year = {2026}
}

@misc{chen2026robodojo,
  author = {Tianxing Chen and Yue Chen and Zixuan Li and Junyuan Tang and Kailun Su and Haoran Lu and Weijie Wan and others},
  title = {{RoboDojo}: A Unified Sim-and-Real Benchmark for Comprehensive Evaluation of Generalist Robot Manipulation Policies},
  year = {2026},
  eprint = {2607.04434},
  archivePrefix = {arXiv},
  howpublished = {arXiv:2607.04434}
}

@misc{robodojoLeaderboard,
  author = {{RoboDojo Benchmark}},
  title = {{RoboDojo} Simulation Leaderboard},
  howpublished = {\url{https://robodojo-benchmark.com/Leaderboard}},
  note = {VLA track, accessed November 22, 2026}
}

\clearpage
\narrowfigsfalse
\beginsupplement
\section{Manipulation benchmarks}
\label{supp:benchmarks}

\paragraph{LIBERO evaluation.}
We evaluate one checkpoint on Spatial, Object, Goal, and Long~\cite{liu2023libero}. Each suite has ten tasks and each task has 50 initial states, each used once. Table~\ref{tab:supp_libero} reports the four rates and their mean. Of the 33 failed episodes, 11 occur on two drawer-related tasks. The same checkpoint is evaluated on all 10,030 LIBERO-Plus instances~\cite{fei2025liberoplus}. Table~\ref{tab:supp_plus} gives the seven perturbation categories and the overall success rate aggregated by the benchmark.

\begin{table}[b]
\centering
\caption{\textbf{LIBERO success by suite (\%).} For UniAct and NinA we average the four LIBERO suites~\cite{liu2023libero} shown here. Other baseline means follow the cited evaluations. Our policy completes 1,967 of 2,000 episodes.}
\label{tab:supp_libero}
\footnotesize
\setlength{\tabcolsep}{1.5pt}
\begin{tabular*}{\linewidth}{@{\extracolsep{\fill}}lrrrrr@{}}
\toprule
Policy & Spatial & Object & Goal & Long & Mean \\
\midrule
UniVLA~\cite{bu2025univla} & 96.5 & 96.8 & 95.6 & 92.0 & 95.2 \\
OpenVLA~\cite{kim2024openvla} & 84.7 & 88.4 & 79.2 & 53.7 & 76.5 \\
OpenVLA-OFT~\cite{kim2025oft} & 97.6 & 98.4 & 97.9 & 94.5 & 97.1\\
$\pi_{0.5}$~\cite{black2025pi05,openpiLibero} & 98.8 & 98.2 & 98.0 & 92.4 & 96.9 \\
MolmoAct-7B-D~\cite{lee2025molmoact} & 87.0 & 95.4 & 87.6 & 77.2 & 86.6 \\
CoT-VLA~\cite{zhao2025cotvla} & 87.5 & 91.6 & 87.6 & 69.0 & 81.1 \\
$\pi_0$~\cite{black2024pi0,kim2025oft} & 96.8 & 98.8 & 95.8 & 85.2 & 94.2 \\
WorldVLA ($512^2$)~\cite{cen2025worldvla} & 87.6 & 96.2 & 83.4 & 60.0 & 81.8 \\
UnifiedVLA~\cite{wang2025unifiedvla} & 95.4 & 98.8 & 93.6 & 94.0 & 95.5 \\
SmolVLA-2.25B~\cite{shukor2025smolvla} & 93.0 & 94.0 & 91.0 & 77.0 & 88.8 \\
UniAct (tuned ACT head)~\cite{zheng2025uniact} & 77.0 & 87.0 & 77.0 & 70.0 & 77.8 \\
NinA (Transformer)~\cite{tarasov2025nina} & 97.0 & 97.8 & 93.8 & 92.0 & 95.2 \\
RoMAN-Flow (NF-IQL)~\cite{romanflow} & 95.0 & 99.4 & 94.6 & 92.2 & 95.3 \\
\midrule
\textbf{\modelname} & 97.4 & 99.8 & 98.4 & 97.8 & 98.4 \\
\bottomrule
\end{tabular*}
\end{table}

\begin{table*}[tb]
\centering
\caption{\textbf{LIBERO-Plus success by perturbation (\%).} Camera varies the viewpoint, Robot the initial robot state, and Layout the placement of objects. The last column gives overall success across benchmark instances. All baseline scores, including the two additional OFT variants, come from Table~2 of LIBERO-Plus~\cite{fei2025liberoplus}.}
\label{tab:supp_plus}
\small
\setlength{\tabcolsep}{4pt}
\begin{tabular*}{\linewidth}{@{\extracolsep{\fill}}lrrrrrrrr@{}}
\toprule
Policy & Camera & Robot & Language & Light & Background & Noise & Layout & Overall \\
\midrule
OpenVLA~\cite{kim2024openvla} & 0.8 & 3.5 & 23.0 & 8.1 & 34.8 & 15.2 & 28.5 & 15.6 \\
OpenVLA-OFT~\cite{kim2025oft} & 56.4 & 31.9 & 79.5 & 88.7 & 93.3 & 75.8 & 74.2 & 69.6 \\
OpenVLA-OFT$_{\mathrm{w}}$~\cite{kim2025oft,fei2025liberoplus} & 10.4 & 38.7 & 70.5 & 76.8 & 93.6 & 49.9 & 69.9 & 55.8 \\
NORA~\cite{hung2025nora} & 2.2 & 37.0 & 65.1 & 45.7 & 58.6 & 12.8 & 62.1 & 39.0 \\
WorldVLA~\cite{cen2025worldvla} & 0.1 & 27.9 & 41.6 & 43.7 & 17.1 & 10.9 & 38.0 & 25.0 \\
UniVLA~\cite{bu2025univla} & 1.8 & 46.2 & 69.6 & 69.0 & 81.0 & 21.2 & 31.9 & 42.9 \\
$\pi_0$~\cite{black2024pi0} & 13.8 & 6.0 & 58.8 & 85.0 & 81.4 & 79.0 & 68.9 & 53.6 \\
$\pi_0$-Fast~\cite{pertsch2025fast} & 65.1 & 21.6 & 61.0 & 73.2 & 73.2 & 74.4 & 68.8 & 61.6 \\
RIPT-VLA~\cite{tan2025riptvla} & 55.2 & 31.2 & 77.6 & 88.4 & 91.6 & 73.5 & 74.2 & 68.4 \\
OpenVLA-OFT$_{\mathrm{m}}$~\cite{kim2025oft,fei2025liberoplus} & 55.6 & 21.7 & 81.0 & 92.7 & 91.0 & 78.6 & 68.7 & 67.9 \\
\midrule
\textbf{\modelname} & 57.0 & 53.8 & 64.8 & 96.9 & 87.4 & 75.8 & 83.7 & 72.6 \\
\bottomrule
\end{tabular*}
\end{table*}

\paragraph{LIBERO inputs and training.}
The action model and its SmolVLM-500M-Instruct encoder~\cite{marafioti2025smolvlm} are trained jointly on demonstrations, starting from vision--language pretraining. Each of two $384\times384$ images yields 36 visual tokens. The 72 image tokens and 50 right-padded text positions give 122 features of width 960. We project them to width 1,024 and prepend a separately projected proprioception token. Actions have three translational increments, three rotational increments, and one gripper command per step. We normalize each action and proprioception coordinate using training-set statistics.

Five shallow autoregressive blocks have two Transformer layers each. The conditioned deep block has 14. All have width 1,024 and 16 attention heads. Rotary embeddings~\cite{su2021roformer} use base 10,000. The deep block assigns positions 0--122 to the context and 123--132 to the actions. Each shallow block counts 0--9 in its processing order. Prefix tokens attend bidirectionally to the context. We shift action predictions by one position and apply the identity at the first position of each block. For raw shift $\beta$ and scale parameter $\alpha$, the shift is $C(\beta)$ and the positive scale is $\log(1+(e-1)\exp(C(\alpha)))$, where $C(v)=4\tanh(v/4)$.

Training uses Gaussian smoothing with $\eta=0.05$ in normalized action space. We evaluate the 200,000-step checkpoint. At temperature 1, inverting six blocks over a ten-step chunk requires $6(10-1)=54$ sequential token evaluations with key/value caching, in addition to processing the prefix. We apply one score correction before restoring control units.

\begin{table*}[tb]
\centering
\caption{\textbf{LIBERO success and inference cost by configuration.} We evaluate all four configurations on LIBERO~\cite{liu2023libero}. Sampling and score times are milliseconds per ten-step chunk on an RTX 4080 SUPER with FP32 and BF16 autocast. Memory is in GB and parameter counts (millions) cover the flow. Vision--language encoding adds $12.11\pm0.01$\,ms.}
\label{tab:supp_abl}
\small
\setlength{\tabcolsep}{3pt}
\begin{tabular*}{\linewidth}{@{\extracolsep{\fill}}lrrrrr rrrr@{}}
\toprule
& \multicolumn{5}{c}{Task success (\%)} & \multicolumn{4}{c}{Inference cost} \\
\cmidrule(lr){2-6}\cmidrule(l){7-10}
Conditioning & Spatial & Object & Goal & Long & Mean & Sampling & Score & Mem. & Params. \\
\midrule
Deep prefix & 97.4 & 99.8 & 98.4 & 97.8 & 98.35 & $50.10\pm0.03$ & $11.89\pm0.02$ & 2.75 & 303 \\
\quad score disabled & 97.2 & 98.8 & 94.4 & 95.4 & 96.45 & \multicolumn{4}{c}{Same checkpoint, score step omitted} \\
Prefix in all blocks & 97.8 & 99.2 & 97.6 & 94.0 & 97.15 & $53.29\pm0.07$ & $13.16\pm0.01$ & 2.79 & 303 \\
AdaLN~\cite{Peebles_2023_ICCV} in all blocks & 92.6 & 97.8 & 93.0 & 88.0 & 92.85 & $71.90\pm0.24$ & $12.95\pm0.01$ & 3.36 & 483 \\
\bottomrule
\end{tabular*}
\end{table*}

\paragraph{Conditioning, denoising, and timing.}
The denoising ablation uses the baseline weights for both evaluations. The all-block prefix and adaptive layer normalization (AdaLN)~\cite{Peebles_2023_ICCV} variants are retrained and both use the score step at inference. With prefix conditioning, extending the context to every block has its largest cost on Long (3.8 percentage points). Holding the all-block placement fixed, switching to AdaLN reduces mean success by 4.3 points. Including encoding, inversion and score correction, the deep-prefix policy takes 74.10\,ms per ten-command chunk (Table~\ref{tab:supp_abl}).

\paragraph{Bimanual data and comparisons.}
We train each RoboTwin 2.0 policy jointly on 50 tasks with an ALOHA-AgileX dual-arm robot~\cite{chen2025robotwin2}. The Qwen3-VL-4B backbone serves as the deep flow block. Together with the shallow flow blocks, it generates 16 steps of 14-dimensional commands, with six joints and one gripper per arm. The clean setting uses 50 demonstrations per task. The augmented setting adds 500 randomized demonstrations per task.

We run ten episodes per task on each test split, for 500 episodes per split and policy. Easy uses clean scenes. Hard randomizes clutter, textures, lighting and table height. We use the benchmark's task-specific step limits and binary success checks. Table~\ref{tab:supp_rt_policy} gives the six sets of counts. Tables~\ref{tab:supp_rt_task_clean}--\ref{tab:supp_rt_scaled_b} give the published baseline results~\cite{starvlaBenchmarks}. The comparisons follow each baseline's training protocol, including single-task fine-tuning for $\pi_0$. The published StarVLA-OFT clean Easy mean covers the 48 tasks with reported scores.

\paragraph{GR-1 Tabletop.}
We train one multi-task policy for the Fourier GR-1's arms, waist and dexterous hands. Following the RoboCasa GR-1 Tabletop benchmark~\cite{starvlaBenchmarks}, we evaluate 50 episodes for each of 24 tasks, with a limit of 720 steps per episode. The policy executes 12 commands from each chunk before replanning. Without classifier-free guidance it succeeds in 651 of 1,200 episodes (54.25\%). At guidance scale 1.5 it succeeds in 686 of 1,200 (57.17\%). Table~\ref{tab:supp_gr1_per_task} compares both settings with the published baselines for each task. Table~\ref{tab:supp_xarm_tasks} gives the success rates for the physical xArm experiments.

\section{Language plans and reward learning}
\label{supp:plans}

\paragraph{Subtask supervision.}
We segment clean demonstrations at gripper openings and closings. Simultaneous events from the two hands form a single step. A captioning model sees the instruction, head-camera images at the start and end of the segment, the gripper event, and the preceding captions. It writes a short imperative specifying the arm, object, and subtask. These annotations can contain errors. For example, one caption names a blue block at the placement step in a handover demonstration whose target is a blue pad.

The two clean-data policies use the same architecture, demonstrations and training schedule. The plan-generating policy additionally learns to produce the current subtask in language. During the first 16 frames of a subtask, the target text is its caption and the progress field contains the preceding caption. Otherwise, progress contains the current caption and the target is just the end-of-plan token. Imitation training adds plan-token cross-entropy, with weight one, to the flow negative log-likelihood averaged over action coordinates. In the supervised policy evaluation, the policy decodes the plan greedily and samples actions conditioned on it. The client retains the last nonempty plan as progress for the next query.

\paragraph{A generated plan in closed loop.}
In the example from the main paper, the policy calls for five actions in order. At step~0 it specifies grasping the red block with the left arm. At step~64 it calls for a transfer to the right arm and at step~160 for release with the left. At step~176 it specifies placing the block on the blue pad with the right arm and at step~208 releasing it. These are paraphrases of the generated commands.

On Easy, success rises from 67.2\% with actions alone to 72.0\% with plans. Eighteen tasks improve, 16 decline and 16 are unchanged. On Hard, success rises from 8.8\% to 10.8\%, with 13 tasks improving, six declining and 31 unchanged. Grouping tasks by the mean number of annotated subtasks gives 16 additional Easy successes across the 15 shortest tasks (at most 2.5 subtasks, $+10.7$ percentage points), 12 across the 25 intermediate tasks (more than 2.5 and at most four, $+4.8$ points) and four fewer across the ten longest tasks (more than four, $-4.0$ points).
The largest Easy gains are on \emph{Click Bell} (one to ten successes in ten episodes), \emph{Click Alarmclock} (one to nine) and \emph{Open Microwave} (one to eight). The largest Easy drop is on \emph{Blocks Ranking Size} (five to one). The two-sided sign test across tasks, excluding ties, gives $p=0.86$ on Easy and $p=0.17$ on Hard.

\paragraph{Block handover with binary rewards.}
We initialize the action-only and plan-generating policies from their respective 100,000-step multi-task imitation checkpoints. A group contains eight episodes with the same initial seed. Successful completion gives a return of one and all other outcomes give zero. We normalize returns within the group. All-success and all-failure groups have no reward contrast and are omitted from training. The collector runs 128 parallel environments for 25 chunk decisions per round. It executes all 16 commands in each sampled chunk, with up to 400 control steps per episode. Completed episodes are replaced, and a group enters training once its eight episodes finish.

\paragraph{GRPO implementation.}
We use GRPO~\cite{shao2024deepseekmath} with AdamW, a learning rate of $10^{-6}$, microbatch size eight, and undiscounted rewards. Each run uses eight NVIDIA L40S GPUs on one node. We omit KL and entropy penalties. Terminal returns supply group-normalized advantages for all valid chunk decisions in a completed episode. We exclude replacement rows outside the completed group. A single clipped ratio per decision uses bounds $[0.80,1.28]$.

In the full update we record the normalized sample $\tilde{\mathbf a}$ and evaluate its joint log density over 16 steps and 14 action coordinates. Each policy computes its own latent $s_\phi(\tilde{\mathbf a})$ and shallow log-determinant, with gradients through the Gaussian scales as well as the means. In the restricted update the shallow transform is fixed, so we can score its latent directly. We detach the predicted Gaussian scales during this update. For a plan-generating policy we sample words at temperature one and add their summed log-probability to the chunk log density before forming the ratio. The rollout uses the sampled chunk after score denoising, conversion to control units, and clipping to $[-1,1]$. We do not differentiate through those execution steps in the GRPO loss.

Both runs reported in the official block-handover comparison use the restricted update. We freeze the shallow blocks and stop gradients through the predicted scales. Gradients pass through the predicted means and their shared backbone. We rescore each decision on the training side before the optimizer steps and hold this reference score fixed during those steps. An episode may span collection rounds, so some chunks can come from an earlier behavior policy. The standard evaluation executes commands one step at a time, whereas training commits to the full chunk.

\paragraph{Evaluation checkpoints.}
For the official Easy test on block handover, we evaluate the action-only policy at GRPO step~330 and the plan-generating policy at step~130, each against its own SFT checkpoint. Each checkpoint is evaluated for 50 episodes. The action-only policy improves from 32 to 46 successes (64\% to 92\%), and the policy with plans improves from 31 to 44 (62\% to 88\%). On seeds shared by each RL policy and its SFT baseline, only the RL policy succeeds on 15 seeds and only SFT succeeds on one for the action-only comparison (49 shared seeds, exact two-sided McNemar $p=0.001$). With plans the corresponding counts are 12 and one (46 shared seeds, $p=0.003$). The action-only run used four optimizer updates per step through step~41 and 16 thereafter. The plan-generating run used 16 throughout. In a separate early evaluation, the frozen-shallow action-only checkpoint scored 58\% at step~20 against an SFT baseline of 66\%. An early full-flow pilot scored 52\% at step~10.

\section{Whole-body control}
\label{supp:wholebody}

\paragraph{Demonstrations and execution.}
Both G1 tasks use MuJoCo through mjlab. To collect demonstrations, we run the privileged SuperMimic tracker~\cite{liao2026supermimic} on BONES-SEED motions retargeted to the G1~\cite{bonesseed} and record the simulated robot's proprioception and the tracker's joint commands. We train each policy to predict those commands from the inputs available for its task. During rollout, the learned policy directly outputs 29 normalized commands per step for the legs, waist, and arms. Command $a_i$ sets the target $q_i^*=q_{\mathrm{default},i}+s_i a_i$, with $s_i=0.25\,\tau_{\max,i}/K_{p,i}$. A fixed servo applies torque $K_{p,i}(q_i^*-q_i)-K_{d,i}\dot q_i$. The gains use a 10\,Hz natural frequency and damping ratio 2. Four 200\,Hz physics and servo steps elapse per 50\,Hz policy step. A chunk spans 16 control steps, or 0.32\,s. The replanning interval determines how many predicted commands the robot executes before the next observation.

\paragraph{Conditions for tracking and text.}
Each proprioceptive vector contains 29 joint angles relative to the default pose, 29 joint velocities, the three components of base angular velocity, and the three components of projected gravity. For tracking, the policy reads the ten most recent vectors. Each reference frame specifies the position and 6D orientation of the head and wrists in a frame centered at the current pelvis and aligned with its yaw. The virtual head is 0.4\,m above the torso origin along its local vertical axis and inherits its orientation. Constructing those goals requires the robot's pelvis pose. In text-to-action, frozen Qwen3-0.6B~\cite{qwen32025} encodes up to 207 instruction tokens. The policy reads the entire state history since the start of the instruction. It receives no reference motion or previous actions.

\paragraph{Three-point tracking evaluation.}
We compare the policies in Table~\ref{tab:supp_g1_tracking} on the first 512 clips from BONES-SEED shard~7. All 512 clips were used for behavior cloning. Each rollout starts from the first reference frame and runs for up to 400 control steps (8\,s), ending earlier at the end of the clip or on a fall. We run each configuration once per clip with seed~0. While the reference is upright, we count a fall if pelvis height drops below 0.35\,m or the projected gravity satisfies $1+g_z>0.7$.

We compute Euclidean position error for the virtual head and each wrist at matched frames. Local error expresses each pose in its own pelvis frame after removing translation and yaw. World error compares poses directly in the simulation frame and includes accumulated drift. We average errors over the steps before termination, then weight each clip equally. We report yaw error separately from the three position errors.

The accompanying videos show 20 LAFAN1 motions and 20 BONES-SEED motions for which \modelname{} stayed upright. Each video shows the reference motion and both policies tracking the same targets from the same initial state. We include the MLP rollout regardless of its outcome.

\begin{table*}[t]
\centering
\caption{\textbf{Three-point tracking in MuJoCo~\cite{todorov2012mujoco}.} We evaluate the same 100,000-step \modelname{} checkpoint on 512 motions, executing either one or four actions from each chunk before replanning ($k=1$ or $4$). The policy receives head and wrist targets and ten frames of proprioception. The privileged teacher also observed the target torso pose relative to the robot's torso when generating demonstrations. Dashes mark unavailable entries.}
\label{tab:supp_g1_tracking}
\widetablesize
\setlength{\tabcolsep}{1.5pt}
\begin{tabular*}{\linewidth}{@{\extracolsep{\fill}}lrr rrrr rrrr r@{}}
\toprule
& & & \multicolumn{4}{c}{Local position error (cm)} & \multicolumn{4}{c}{World position error (cm)} & \\
\cmidrule(lr){4-7}\cmidrule(lr){8-11}
Policy & $k$ & Falls / 512 & Head & L wrist & R wrist & Mean & Head & L wrist & R wrist & Mean & Yaw ($^\circ$) \\
\midrule
\modelname{} & 1 & 2 & 2.2 & 3.3 & 3.2 & 2.9 & 6.8 & 7.0 & 6.9 & 6.9 & 4.0 \\
                        & 4 & 10 & --- & --- & --- & 3.0 & --- & --- & --- & 6.9 & 4.0 \\
MLP (width 4,096) & 1 & 195 & 3.2 & 5.6 & 5.2 & 4.7 & 9.6 & 10.1 & 9.5 & 9.7 & 7.1 \\
Privileged teacher & --- & 0 & --- & --- & --- & --- & --- & --- & --- & 5.7 & 2.4 \\
\bottomrule
\end{tabular*}
\end{table*}

\begin{table*}[t]
\centering
\caption{\textbf{Instruction following on the G1.} TMR~\cite{petrovich2023tmr} ranks the true caption among 32 candidates. The vision--language judge evaluates completion and selects a caption from five. Fractions give positive completion judgments or correct selections per video. Reference motions have one video per clip. Each policy has two. At guidance scales 2 and 3, the full flow falls in 6 and 8 of 500 rollouts (1.2\%, 1.6\%). The distilled decoder falls in 14 and 16 (2.8\%, 3.2\%).}
\label{tab:supp_g1_text}
\small
\setlength{\tabcolsep}{3pt}
\begin{tabular*}{\linewidth}{@{\extracolsep{\fill}}lr rrr rr rr@{}}
\toprule
 & & \multicolumn{3}{c}{TMR, all clips} & \multicolumn{2}{c}{Judge, all clips} & \multicolumn{2}{c}{Judge, held-out motion names} \\
\cmidrule(lr){3-5}\cmidrule(lr){6-7}\cmidrule(l){8-9}
Motion & CFG & R@1 (\%) & R@3 (\%) & Score & Complete & Match & Complete & Match \\
\midrule
Reference motion & --- & 31.5 & 54.2 & 0.633 & 177/250 & 133/250 & 37/50 & 36/50 \\
Full flow & 2 & 25.8 & 49.3 & 0.617 & 302/500 & 245/500 & 66/100 & 57/100 \\
Full flow & 3 & 27.2 & 49.3 & 0.617 & 314/500 & 245/500 & 66/100 & 61/100 \\
Distilled ($w=1$) & 2 & 20.6 & 40.1 & 0.604 & 269/500 & 223/500 & 60/100 & 60/100 \\
Distilled ($w=1$) & 3 & 21.8 & 42.0 & 0.606 & 288/500 & 242/500 & 62/100 & 59/100 \\
\bottomrule
\end{tabular*}
\end{table*}

\paragraph{Packed training and caching.}
A unit is a whole clip or a captioned segment, selected with equal probability. We pack at most eight units into a fixed layout of $8\times208$ text slots, 2,048 state slots and $240\times16$ action slots, allowing one compiled FlexAttention kernel. The first chunk starts uniformly in 0--15 and subsequent gaps are sampled uniformly from 1--16. Only complete chunks are used. If the chunk slots fill up, we sample starts uniformly from the candidate set across the unit. Text dropout has probability 0.1, and the instruction receives a duration cue with probability 0.5.

Tokens in different units cannot attend to one another. A state sees its unit's text and states through its own time. Each chunk sees the text, states through its start time $t$, and its own shifted latent prefix. It cannot see other chunks. Rotary positions are 0 for text, $i$ for state $s_i$, and $t+j$ for chunk slot $j$. At inference the text is cached once, each observed state is appended to that cache, and each chunk uses a temporary cache for its own latents. With classifier-free guidance, the null-text cache receives the same states as the conditional one.

\paragraph{Distilling the decoder.}
The frozen teacher is the text-conditioned flow after 60,000 imitation steps. We perturb normalized demonstration chunks with Gaussian noise of standard deviation 0.1. The teacher computes a deep-space latent and hidden state at each position and supplies the score-corrected action as the regression target. The student is a four-layer Transformer of width 384 with six heads. We concatenate the latent and layer-normalized hidden state at each position and add learned position and window embeddings. It minimizes squared error to the teacher for a window sampled per chunk from $\{0,1,2,4,8,16\}$, with shared parameters across windows.

The full decoder samples all 16 deep latents, inverts three shallow blocks, and evaluates the input gradient of the log density. The distilled decoder retains deep-block sampling and replaces the shallow inversion and score computation with one small forward pass. For $k$ executed steps and lookahead $w$, it samples $\min(16,k+w)$ latents.

\paragraph{Text-to-action evaluation.}
We condition on the generated short caption for each of 250 clips (248 distinct instructions). Training included 200 of these clip--caption pairs. The remaining 50 clips have held-out motion names, and both the clips and their captions were excluded from training. We evaluate the 60,000-step flow and its distilled decoder ($w=1$) in closed loop using FP32 eager inference, $k=1$, and seeds~0 and~1 for each clip. Table~\ref{tab:supp_g1_text} compares the simulated rollouts with the original dataset motions using the same evaluators. Across the 50 held-out clips, both decoders stayed upright in all 100 rollouts at each guidance scale.

For retrieval, we map the simulated G1 motion by forward kinematics to an approximate 22-joint SMPL skeleton at 20\,Hz. We use a frozen TMR model pretrained on HumanML3D~\cite{petrovich2023tmr,guo2022humanml3d}. For each motion we rank its instruction against 31 distractor captions from other evaluation clips. We average over 20 candidate sets fixed per clip and over both policy seeds. Random ranking gives 3.1\% R@1 and 9.4\% R@3.

For the visual judgments, Qwen3.8-27B-FP8 receives an unlabelled video of a single robot. The rendering and robot color are the same for all motion sources, and the judge uses greedy decoding with thinking disabled. The prompt explains that the robot mimes object interactions empty-handed. Given the target instruction, the judge answers whether the robot performs it. With a mismatched instruction it rejects 187 of 250 reference videos (74.8\%). In a separate five-way test we fix the candidate captions and their order per clip across methods, seeds, and guidance scales. Chance accuracy is 20\%. We count unparseable answers as errors (at most seven per 500 rollouts).

\paragraph{Replanning latency.}
We time inference separately on an NVIDIA L40S at batch size one with a 400-step state history. Each measurement synchronizes the GPU before and after appending one state and planning the next command. Text encoding and prefill occur once per instruction and are outside this interval, as are simulation and observation transfer. With BF16 and CUDA graphs, median distilled decoding time is 6.3\,ms at CFG~1 and 7.0\,ms at CFG~2 or~3. At CFG~1, full decoding takes 47.8\,ms through shallow inversion and 68.2\,ms with the score step included. The full decoder was also timed at 120.1\,ms in FP32 at CFG~2 with the score step. Full-decoder BF16 timing at CFG~2 and~3 and BF16 closed-loop scores remain unmeasured.

\section{Task-level evaluation}
\label{supp:task_results}
\subsection{RoboTwin 2.0}
\begin{robotwintable}
{\textbf{\modelname{} on the 50 RoboTwin 2.0 tasks.} Each Easy or Hard entry counts successful episodes out of ten. The first two policies use clean demonstrations, with or without generated language plans. The third uses clean and randomized demonstrations and generates actions only. The subtasks column gives the mean number of annotated subtasks per clean demonstration. The last row reports success across all 500 episodes per condition.}
{tab:supp_rt_policy}
{lrrrrrrr}
{
\toprule
 & & \multicolumn{4}{c}{Clean demonstrations} & \multicolumn{2}{c}{Clean + randomized} \\
\cmidrule(lr){3-6}\cmidrule(lr){7-8}
 & & \multicolumn{2}{c}{Actions only} & \multicolumn{2}{c}{Plan and actions} & \multicolumn{2}{c}{Actions only} \\
\cmidrule(lr){3-4}\cmidrule(lr){5-6}\cmidrule(lr){7-8}
Task & Subtasks & Easy & Hard & Easy & Hard & Easy & Hard \\
\midrule
}
Adjust Bottle & 2 & 10 & 0 & 10 & 0 & 10 & 10 \\
Beat Block Hammer & 2 & 9 & 0 & 8 & 0 & 9 & 8 \\
Blocks Ranking RGB & 7 & 9 & 0 & 9 & 0 & 9 & 10 \\
Blocks Ranking Size & 7 & 5 & 0 & 1 & 1 & 8 & 8 \\
Click Alarmclock & 2 & 1 & 2 & 9 & 3 & 6 & 0 \\
Click Bell & 2 & 1 & 3 & 10 & 8 & 10 & 9 \\
Dump Bin Bigbin & 2.9 & 9 & 3 & 10 & 0 & 10 & 10 \\
Grab Roller & 2 & 10 & 7 & 9 & 8 & 10 & 10 \\
Handover Block & 5 & 5 & 0 & 6 & 0 & 9 & 10 \\
Handover Mic & 4 & 10 & 1 & 10 & 2 & 10 & 9 \\
\addlinespace[2pt]
Hanging Mug & 5 & 3 & 0 & 4 & 0 & 4 & 4 \\
Lift Pot & 2 & 0 & 0 & 0 & 0 & 9 & 10 \\
Move Can Pot & 3 & 8 & 0 & 8 & 0 & 9 & 10 \\
Move Pillbottle Pad & 3 & 8 & 0 & 9 & 0 & 10 & 10 \\
Move Playingcard Away & 3 & 7 & 0 & 8 & 0 & 10 & 10 \\
Move Stapler Pad & 3 & 2 & 0 & 2 & 0 & 8 & 7 \\
Open Laptop & 2 & 8 & 0 & 10 & 1 & 10 & 10 \\
Open Microwave & 2 & 1 & 1 & 8 & 0 & 9 & 9 \\
Pick Diverse Bottles & 2 & 5 & 1 & 4 & 1 & 6 & 8 \\
Pick Dual Bottles & 2 & 8 & 2 & 6 & 1 & 9 & 10 \\
\addlinespace[2pt]
Place A2B Left & 3 & 4 & 1 & 8 & 1 & 9 & 10 \\
Place A2B Right & 3 & 3 & 1 & 6 & 1 & 8 & 8 \\
Place Bread Basket & 4.1 & 7 & 1 & 7 & 0 & 9 & 9 \\
Place Bread Skillet & 3 & 9 & 0 & 9 & 0 & 10 & 9 \\
Place Burger Fries & 4 & 9 & 1 & 10 & 1 & 10 & 10 \\
Place Can Basket & 4 & 7 & 0 & 10 & 0 & 7 & 8 \\
Place Cans Plasticbox & 4 & 4 & 1 & 10 & 2 & 10 & 10 \\
Place Container Plate & 3 & 10 & 1 & 10 & 1 & 10 & 10 \\
Place Dual Shoes & 4 & 3 & 0 & 3 & 0 & 10 & 9 \\
Place Empty Cup & 3 & 10 & 0 & 9 & 0 & 10 & 10 \\
\addlinespace[2pt]
Place Fan & 3 & 6 & 0 & 4 & 0 & 10 & 9 \\
Place Mouse Pad & 3 & 3 & 0 & 0 & 0 & 9 & 9 \\
Place Object Basket & 4 & 8 & 0 & 9 & 0 & 10 & 8 \\
Place Object Scale & 3 & 7 & 0 & 6 & 0 & 10 & 9 \\
Place Object Stand & 3 & 9 & 1 & 9 & 4 & 10 & 9 \\
Place Phone Stand & 3 & 7 & 0 & 9 & 0 & 9 & 10 \\
Place Shoe & 3 & 4 & 0 & 5 & 0 & 10 & 10 \\
Press Stapler & 2 & 9 & 5 & 8 & 6 & 10 & 10 \\
Put Bottles Dustbin & 10.5 & 8 & 0 & 7 & 0 & 10 & 9 \\
Put Object Cabinet & 4 & 7 & 0 & 4 & 1 & 8 & 7 \\
\addlinespace[2pt]
Rotate QRcode & 3 & 6 & 1 & 7 & 1 & 10 & 7 \\
Scan Object & 2 & 8 & 1 & 7 & 0 & 9 & 10 \\
Shake Bottle Horizontally & 2 & 10 & 5 & 10 & 7 & 10 & 9 \\
Shake Bottle & 2 & 10 & 5 & 10 & 1 & 10 & 9 \\
Stack Blocks Three & 7 & 8 & 0 & 8 & 0 & 10 & 8 \\
Stack Blocks Two & 5 & 10 & 0 & 10 & 0 & 9 & 10 \\
Stack Bowls Three & 7 & 8 & 0 & 8 & 0 & 9 & 7 \\
Stack Bowls Two & 5 & 10 & 0 & 9 & 1 & 10 & 10 \\
Stamp Seal & 3 & 6 & 0 & 3 & 0 & 9 & 10 \\
Turn Switch & 2 & 7 & 0 & 4 & 2 & 9 & 8 \\
\midrule
\textbf{Overall (\%)} &  & 67.2 & 8.8 & 72.0 & 10.8 & 91.8 & 88.6 \\
\bottomrule
\end{robotwintable}

\robotwintablebreak
\begin{robotwintable}
{\textbf{RoboTwin 2.0 baseline success by task after training on clean demonstrations.} Entries are success rates (\%) from the standard benchmark comparison~\cite{starvlaBenchmarks}. Column labels follow the release. DP denotes Diffusion Policy. A dash marks an unreported score.}
{tab:supp_rt_task_clean}
{lrrrrrrrrrrrr}
{
\toprule
 & \multicolumn{1}{c}{VLAct-OFT} & \multicolumn{2}{c}{RDT} & \multicolumn{2}{c}{$\pi_0$} & \multicolumn{2}{c}{ACT} & \multicolumn{2}{c}{DP} & \multicolumn{2}{c}{DP3} & \multicolumn{1}{c}{StarVLA-OFT} \\
\cmidrule(lr){2-2}\cmidrule(lr){3-4}\cmidrule(lr){5-6}\cmidrule(lr){7-8}\cmidrule(lr){9-10}\cmidrule(lr){11-12}\cmidrule(lr){13-13}
Task & Clean & Easy & Hard & Easy & Hard & Easy & Hard & Easy & Hard & Easy & Hard & Easy \\
\midrule
}
Adjust Bottle & 100 & 81 & 75 & 90 & 56 & 97 & 23 & 97 & 0 & 99 & 3 & 96 \\
Beat Block Hammer & 89 & 77 & 37 & 43 & 21 & 56 & 3 & 42 & 0 & 72 & 8 & 58 \\
Blocks Ranking RGB & 92 & 3 & 0 & 19 & 5 & 1 & 0 & 0 & 0 & 3 & 0 & 45 \\
Blocks Ranking Size & 69 & 0 & 0 & 7 & 1 & 0 & 0 & 1 & 0 & 2 & 0 & 27 \\
Click Alarmclock & 98 & 61 & 12 & 63 & 11 & 32 & 4 & 61 & 5 & 77 & 14 & 91 \\
Click Bell & 99 & 80 & 9 & 44 & 3 & 58 & 3 & 54 & 0 & 90 & 0 & 94 \\
Dump Bin Bigbin & 98 & 64 & 32 & 83 & 24 & 68 & 1 & 49 & 0 & 85 & 53 & 68 \\
Grab Roller & 99 & 74 & 43 & 96 & 80 & 94 & 25 & 98 & 0 & 98 & 2 & 93 \\
Handover Block & 67 & 45 & 14 & 45 & 8 & 42 & 0 & 10 & 0 & 70 & 0 & 0 \\
Handover Mic & 100 & 90 & 31 & 98 & 13 & 85 & 0 & 53 & 0 & 100 & 3 & 39 \\
\addlinespace[2pt]
Hanging Mug & 34 & 23 & 16 & 11 & 3 & 7 & 0 & 8 & 0 & 17 & 1 & 15 \\
Lift Pot & 87 & 72 & 9 & 84 & 36 & 88 & 0 & 39 & 0 & 97 & 0 & 0 \\
Move Can Pot & 71 & 25 & 12 & 58 & 21 & 22 & 4 & 39 & 0 & 70 & 6 & 50 \\
Move Pillbottle Pad & 88 & 8 & 0 & 21 & 1 & 0 & 0 & 1 & 0 & 41 & 0 & 54 \\
Move Playingcard Away & 95 & 43 & 11 & 53 & 22 & 36 & 0 & 47 & 0 & 68 & 3 & 69 \\
Move Stapler Pad & 38 & 2 & 0 & 0 & 2 & 0 & 0 & 1 & 0 & 12 & 0 & 12 \\
Open Laptop & 72 & 59 & 32 & 85 & 46 & 56 & 0 & 49 & 0 & 82 & 7 & 31 \\
Open Microwave & 81 & 37 & 20 & 80 & 50 & 86 & 0 & 5 & 0 & 61 & 22 & --- \\
Pick Diverse Bottles & 50 & 2 & 0 & 27 & 6 & 7 & 0 & 6 & 0 & 52 & 1 & 30 \\
Pick Dual Bottles & 76 & 42 & 13 & 57 & 12 & 31 & 0 & 24 & 0 & 60 & 1 & 43 \\
\addlinespace[2pt]
Place A2B Left & 87 & 3 & 1 & 31 & 1 & 1 & 0 & 2 & 0 & 46 & 2 & 20 \\
Place A2B Right & 77 & 1 & 1 & 27 & 6 & 0 & 0 & 13 & 0 & 49 & 0 & 22 \\
Place Bread Basket & 86 & 10 & 2 & 17 & 4 & 6 & 0 & 14 & 0 & 26 & 1 & 52 \\
Place Bread Skillet & 84 & 5 & 1 & 23 & 1 & 7 & 0 & 11 & 0 & 19 & 0 & 56 \\
Place Burger Fries & 98 & 50 & 27 & 80 & 4 & 49 & 0 & 72 & 0 & 72 & 18 & 96 \\
Place Can Basket & 68 & 19 & 6 & 41 & 5 & 1 & 0 & 18 & 0 & 67 & 2 & 63 \\
Place Cans Plasticbox & 100 & 6 & 5 & 34 & 2 & 16 & 0 & 40 & 0 & 48 & 3 & 81 \\
Place Container Plate & 100 & 78 & 17 & 88 & 45 & 72 & 1 & 41 & 0 & 86 & 1 & 99 \\
Place Dual Shoes & 82 & 4 & 4 & 15 & 0 & 9 & 0 & 8 & 0 & 13 & 0 & 28 \\
Place Empty Cup & 96 & 56 & 7 & 37 & 11 & 61 & 0 & 37 & 0 & 65 & 1 & 72 \\
\addlinespace[2pt]
Place Fan & 77 & 12 & 2 & 20 & 10 & 1 & 0 & 3 & 0 & 36 & 1 & 28 \\
Place Mouse Pad & 45 & 1 & 0 & 7 & 1 & 0 & 0 & 0 & 0 & 4 & 1 & 9 \\
Place Object Basket & 78 & 33 & 17 & 16 & 2 & 15 & 0 & 15 & 0 & 65 & 0 & 40 \\
Place Object Scale & 85 & 1 & 0 & 10 & 0 & 0 & 0 & 1 & 0 & 15 & 0 & 19 \\
Place Object Stand & 93 & 15 & 5 & 36 & 11 & 1 & 0 & 22 & 0 & 60 & 0 & 48 \\
Place Phone Stand & 68 & 15 & 6 & 35 & 7 & 2 & 0 & 13 & 0 & 44 & 2 & 24 \\
Place Shoe & 90 & 35 & 7 & 28 & 6 & 5 & 0 & 23 & 0 & 58 & 2 & 63 \\
Press Stapler & 86 & 41 & 24 & 62 & 29 & 31 & 6 & 6 & 0 & 69 & 3 & 60 \\
Put Bottles Dustbin & 70 & 21 & 4 & 54 & 13 & 27 & 1 & 22 & 0 & 60 & 21 & --- \\
Put Object Cabinet & 48 & 33 & 18 & 68 & 18 & 15 & 0 & 42 & 0 & 72 & 1 & 35 \\
\addlinespace[2pt]
Rotate QRcode & 79 & 50 & 5 & 68 & 15 & 1 & 0 & 13 & 0 & 74 & 1 & 50 \\
Scan Object & 83 & 4 & 1 & 18 & 1 & 2 & 0 & 9 & 0 & 31 & 1 & 13 \\
Shake Bottle Horizontally & 100 & 84 & 51 & 99 & 51 & 63 & 4 & 59 & 18 & 100 & 25 & 98 \\
Shake Bottle & 100 & 74 & 45 & 97 & 60 & 74 & 10 & 65 & 8 & 98 & 19 & 98 \\
Stack Blocks Three & 82 & 2 & 0 & 17 & 0 & 0 & 0 & 0 & 0 & 1 & 0 & 41 \\
Stack Blocks Two & 93 & 21 & 2 & 42 & 1 & 25 & 0 & 7 & 0 & 24 & 0 & 83 \\
Stack Bowls Three & 87 & 51 & 17 & 66 & 24 & 48 & 0 & 63 & 0 & 57 & 5 & 62 \\
Stack Bowls Two & 99 & 76 & 30 & 91 & 41 & 82 & 0 & 61 & 0 & 83 & 6 & 90 \\
Stamp Seal & 45 & 1 & 0 & 3 & 4 & 2 & 0 & 2 & 0 & 18 & 0 & 27 \\
Turn Switch & 36 & 35 & 15 & 27 & 23 & 5 & 2 & 36 & 1 & 46 & 8 & 26 \\
\bottomrule
\end{robotwintable}

\robotwintablebreak
\begin{robotwintable}
{\textbf{RoboTwin 2.0 baseline success by task after training on clean and randomized demonstrations.} The data-scaling benchmark lists 50 clean and 500 randomized demonstrations per task~\cite{starvlaBenchmarks}. Entries are success rates (\%) under each published test condition. Table~\ref{tab:supp_rt_scaled_b} gives the remaining baselines.}
{tab:supp_rt_scaled_a}
{lrrrrrrrrrr}
{
\toprule
 & \multicolumn{2}{c}{VLAct-OFT} & \multicolumn{2}{c}{VLAct-GR00T} & \multicolumn{2}{c}{VLAct-PI} & \multicolumn{2}{c}{StarVLA-OFT} & \multicolumn{2}{c}{$\pi_0$} \\
\cmidrule(lr){2-3}\cmidrule(lr){4-5}\cmidrule(lr){6-7}\cmidrule(lr){8-9}\cmidrule(lr){10-11}
Task & Clean & Random & Clean & Random & Clean & Random & Easy & Hard & Easy & Hard \\
\midrule
}
Adjust Bottle & 100 & 99 & 100 & 96 & 100 & 100 & 100 & 99 & 99 & 95 \\
Beat Block Hammer & 91 & 82 & 93 & 94 & 93 & 93 & 93 & 92 & 79 & 84 \\
Blocks Ranking RGB & 100 & 99 & 92 & 84 & 100 & 100 & 99 & 98 & 80 & 63 \\
Blocks Ranking Size & 94 & 91 & 85 & 82 & 94 & 87 & 79 & 80 & 14 & 5 \\
Click Alarmclock & 91 & 96 & 100 & 100 & 90 & 88 & 58 & 51 & 77 & 68 \\
Click Bell & 100 & 99 & 100 & 100 & 100 & 99 & 23 & 27 & 71 & 48 \\
Dump Bin Bigbin & 98 & 99 & 85 & 93 & 98 & 96 & 91 & 94 & 88 & 83 \\
Grab Roller & 95 & 100 & 98 & 99 & 97 & 98 & 100 & 100 & 98 & 94 \\
Handover Block & 95 & 89 & 92 & 89 & 97 & 89 & 97 & 93 & 47 & 31 \\
Handover Mic & 99 & 99 & 94 & 96 & 99 & 98 & 98 & 96 & 97 & 97 \\
\addlinespace[2pt]
Hanging Mug & 42 & 44 & 44 & 49 & 33 & 41 & 34 & 29 & 14 & 11 \\
Lift Pot & 100 & 99 & 100 & 100 & 100 & 100 & 100 & 100 & 80 & 72 \\
Move Can Pot & 89 & 94 & 88 & 85 & 84 & 91 & 91 & 90 & 68 & 48 \\
Move Pillbottle Pad & 98 & 100 & 98 & 98 & 99 & 100 & 98 & 100 & 67 & 46 \\
Move Playingcard Away & 99 & 99 & 100 & 100 & 100 & 100 & 100 & 98 & 74 & 65 \\
Move Stapler Pad & 86 & 88 & 82 & 87 & 81 & 81 & 74 & 90 & 41 & 24 \\
Open Laptop & 100 & 100 & 98 & 99 & 98 & 99 & 98 & 100 & 71 & 81 \\
Open Microwave & 100 & 95 & 59 & 66 & 99 & 99 & 28 & 39 & 4 & 32 \\
Pick Diverse Bottles & 81 & 84 & 88 & 91 & 83 & 91 & 87 & 86 & 69 & 31 \\
Pick Dual Bottles & 95 & 95 & 100 & 100 & 98 & 92 & 91 & 93 & 59 & 37 \\
\addlinespace[2pt]
Place A2B Left & 93 & 96 & 93 & 95 & 96 & 97 & 90 & 95 & 43 & 47 \\
Place A2B Right & 95 & 97 & 93 & 93 & 100 & 98 & 88 & 95 & 39 & 34 \\
Place Bread Basket & 94 & 93 & 90 & 92 & 96 & 96 & 91 & 78 & 62 & 46 \\
Place Bread Skillet & 95 & 89 & 91 & 87 & 92 & 91 & 89 & 80 & 66 & 49 \\
Place Burger Fries & 98 & 100 & 97 & 97 & 99 & 100 & 100 & 100 & 81 & 76 \\
Place Can Basket & 83 & 81 & 80 & 72 & 81 & 81 & 75 & 75 & 55 & 46 \\
Place Cans Plasticbox & 100 & 99 & 100 & 97 & 99 & 99 & 100 & 99 & 63 & 45 \\
Place Container Plate & 98 & 100 & 98 & 100 & 99 & 100 & 99 & 99 & 97 & 92 \\
Place Dual Shoes & 99 & 96 & 97 & 98 & 96 & 94 & 91 & 89 & 59 & 51 \\
Place Empty Cup & 100 & 100 & 100 & 100 & 100 & 100 & 100 & 100 & 91 & 85 \\
\addlinespace[2pt]
Place Fan & 98 & 99 & 94 & 96 & 100 & 97 & 94 & 95 & 66 & 71 \\
Place Mouse Pad & 85 & 94 & 88 & 86 & 92 & 94 & 87 & 94 & 20 & 20 \\
Place Object Basket & 88 & 81 & 86 & 86 & 87 & 89 & 93 & 94 & 67 & 70 \\
Place Object Scale & 99 & 94 & 94 & 92 & 98 & 99 & 93 & 93 & 57 & 52 \\
Place Object Stand & 98 & 100 & 93 & 91 & 96 & 95 & 99 & 98 & 82 & 68 \\
Place Phone Stand & 90 & 98 & 94 & 97 & 91 & 97 & 86 & 95 & 49 & 53 \\
Place Shoe & 100 & 100 & 99 & 100 & 99 & 100 & 96 & 100 & 76 & 76 \\
Press Stapler & 96 & 98 & 98 & 96 & 98 & 97 & 99 & 96 & 44 & 37 \\
Put Bottles Dustbin & 94 & 98 & 92 & 96 & 95 & 96 & 90 & 85 & 65 & 56 \\
Put Object Cabinet & 89 & 87 & 91 & 92 & 91 & 93 & 89 & 91 & 73 & 60 \\
\addlinespace[2pt]
Rotate QRcode & 83 & 85 & 90 & 92 & 89 & 96 & 88 & 90 & 74 & 70 \\
Scan Object & 95 & 96 & 96 & 98 & 96 & 97 & 94 & 91 & 55 & 42 \\
Shake Bottle Horizontally & 100 & 99 & 99 & 100 & 100 & 99 & 100 & 100 & 98 & 92 \\
Shake Bottle & 100 & 99 & 100 & 99 & 100 & 100 & 100 & 100 & 94 & 91 \\
Stack Blocks Three & 94 & 86 & 73 & 80 & 94 & 94 & 94 & 86 & 72 & 52 \\
Stack Blocks Two & 99 & 99 & 98 & 96 & 99 & 100 & 100 & 100 & 93 & 79 \\
Stack Bowls Three & 85 & 88 & 82 & 79 & 92 & 92 & 95 & 91 & 77 & 75 \\
Stack Bowls Two & 96 & 99 & 94 & 90 & 99 & 100 & 99 & 100 & 94 & 95 \\
Stamp Seal & 83 & 95 & 75 & 84 & 85 & 93 & 86 & 90 & 46 & 33 \\
Turn Switch & 74 & 78 & 81 & 81 & 67 & 83 & 65 & 62 & 41 & 42 \\
\bottomrule
\end{robotwintable}

\robotwintablebreak

\begin{robotwintable}
{\textbf{Additional baselines for the RoboTwin 2.0 data-scaling comparison.} Each entry gives task success (\%) on Easy or Hard under the same benchmark protocol as Table~\ref{tab:supp_rt_scaled_a}~\cite{starvlaBenchmarks}. The two LingBot-VLA configurations differ in their use of depth observations.}
{tab:supp_rt_scaled_b}
{lrrrrrrrrrr}
{
\toprule
 & \multicolumn{2}{c}{$\pi_{0.5}$} & \multicolumn{2}{c}{X-VLA} & \multicolumn{2}{c}{Motus} & \multicolumn{2}{c}{LingBot-VLA (no depth)} & \multicolumn{2}{c}{LingBot-VLA (depth)} \\
\cmidrule(lr){2-3}\cmidrule(lr){4-5}\cmidrule(lr){6-7}\cmidrule(lr){8-9}\cmidrule(lr){10-11}
Task & Easy & Hard & Easy & Hard & Easy & Hard & Easy & Hard & Easy & Hard \\
\midrule
}
Adjust Bottle & 100 & 99 & 100 & 99 & 89 & 93 & 100 & 100 & 100 & 100 \\
Beat Block Hammer & 96 & 93 & 92 & 88 & 95 & 88 & 87 & 91 & 92 & 89 \\
Blocks Ranking RGB & 92 & 85 & 83 & 83 & 99 & 97 & 92 & 91 & 92 & 91 \\
Blocks Ranking Size & 49 & 26 & 67 & 74 & 75 & 63 & 66 & 73 & 76 & 70 \\
Click Alarmclock & 98 & 89 & 99 & 99 & 100 & 100 & 93 & 26 & 97 & 43 \\
Click Bell & 99 & 66 & 100 & 100 & 100 & 100 & 32 & 19 & 43 & 36 \\
Dump Bin Bigbin & 92 & 97 & 79 & 77 & 95 & 91 & 97 & 92 & 97 & 97 \\
Grab Roller & 100 & 100 & 100 & 100 & 100 & 100 & 100 & 99 & 100 & 100 \\
Handover Block & 66 & 57 & 73 & 37 & 86 & 73 & 80 & 83 & 83 & 95 \\
Handover Mic & 98 & 97 & 0 & 0 & 78 & 63 & 94 & 98 & 94 & 99 \\
\addlinespace[2pt]
Hanging Mug & 18 & 17 & 23 & 27 & 38 & 38 & 32 & 27 & 34 & 53 \\
Lift Pot & 96 & 85 & 99 & 100 & 96 & 99 & 100 & 99 & 100 & 100 \\
Move Can Pot & 51 & 55 & 89 & 86 & 34 & 74 & 79 & 84 & 89 & 87 \\
Move Pillbottle Pad & 84 & 61 & 73 & 71 & 93 & 96 & 93 & 94 & 92 & 90 \\
Move Playingcard Away & 96 & 84 & 93 & 98 & 100 & 96 & 96 & 99 & 98 & 100 \\
Move Stapler Pad & 56 & 42 & 78 & 73 & 83 & 85 & 74 & 49 & 74 & 48 \\
Open Laptop & 90 & 96 & 93 & 100 & 95 & 91 & 96 & 96 & 98 & 96 \\
Open Microwave & 34 & 77 & 79 & 71 & 95 & 91 & 91 & 75 & 91 & 92 \\
Pick Diverse Bottles & 81 & 71 & 58 & 36 & 90 & 91 & 79 & 86 & 88 & 85 \\
Pick Dual Bottles & 93 & 63 & 47 & 36 & 96 & 90 & 82 & 95 & 99 & 90 \\
\addlinespace[2pt]
Place A2B Left & 87 & 82 & 48 & 49 & 82 & 79 & 86 & 83 & 89 & 85 \\
Place A2B Right & 87 & 84 & 36 & 36 & 90 & 87 & 74 & 77 & 80 & 80 \\
Place Bread Basket & 77 & 64 & 81 & 71 & 91 & 94 & 92 & 93 & 95 & 93 \\
Place Bread Skillet & 85 & 66 & 77 & 67 & 86 & 83 & 90 & 89 & 90 & 92 \\
Place Burger Fries & 94 & 87 & 94 & 94 & 98 & 98 & 95 & 96 & 98 & 94 \\
Place Can Basket & 62 & 62 & 49 & 52 & 81 & 76 & 68 & 78 & 75 & 72 \\
Place Cans Plasticbox & 94 & 84 & 97 & 98 & 98 & 94 & 97 & 100 & 100 & 98 \\
Place Container Plate & 99 & 95 & 97 & 95 & 98 & 99 & 99 & 99 & 99 & 100 \\
Place Dual Shoes & 75 & 75 & 79 & 88 & 93 & 87 & 80 & 83 & 87 & 86 \\
Place Empty Cup & 100 & 99 & 100 & 98 & 99 & 98 & 100 & 100 & 100 & 100 \\
\addlinespace[2pt]
Place Fan & 87 & 85 & 80 & 75 & 91 & 87 & 91 & 79 & 92 & 87 \\
Place Mouse Pad & 60 & 39 & 70 & 70 & 66 & 68 & 82 & 78 & 86 & 79 \\
Place Object Basket & 80 & 76 & 44 & 39 & 81 & 87 & 90 & 91 & 90 & 88 \\
Place Object Scale & 86 & 80 & 52 & 74 & 88 & 85 & 84 & 90 & 90 & 88 \\
Place Object Stand & 91 & 85 & 86 & 88 & 98 & 97 & 97 & 93 & 93 & 88 \\
Place Phone Stand & 81 & 81 & 88 & 87 & 87 & 86 & 92 & 93 & 90 & 87 \\
Place Shoe & 92 & 93 & 96 & 95 & 99 & 97 & 99 & 94 & 99 & 99 \\
Press Stapler & 87 & 83 & 92 & 98 & 93 & 98 & 90 & 88 & 86 & 93 \\
Put Bottles Dustbin & 84 & 79 & 74 & 77 & 81 & 79 & 88 & 92 & 92 & 93 \\
Put Object Cabinet & 80 & 79 & 46 & 48 & 88 & 71 & 92 & 86 & 85 & 88 \\
\addlinespace[2pt]
Rotate QRcode & 89 & 87 & 34 & 33 & 89 & 73 & 93 & 84 & 86 & 82 \\
Scan Object & 72 & 65 & 14 & 36 & 67 & 66 & 91 & 97 & 92 & 96 \\
Shake Bottle Horizontally & 99 & 99 & 100 & 100 & 100 & 98 & 100 & 100 & 99 & 98 \\
Shake Bottle & 99 & 97 & 99 & 100 & 100 & 97 & 99 & 100 & 100 & 99 \\
Stack Blocks Three & 91 & 76 & 6 & 10 & 91 & 95 & 92 & 99 & 96 & 95 \\
Stack Blocks Two & 97 & 100 & 92 & 87 & 100 & 98 & 100 & 100 & 100 & 99 \\
Stack Bowls Three & 77 & 71 & 76 & 86 & 79 & 87 & 72 & 83 & 71 & 77 \\
Stack Bowls Two & 95 & 96 & 96 & 93 & 98 & 98 & 92 & 95 & 90 & 97 \\
Stamp Seal & 79 & 55 & 76 & 82 & 93 & 92 & 76 & 86 & 74 & 77 \\
Turn Switch & 62 & 54 & 40 & 61 & 84 & 78 & 61 & 65 & 67 & 63 \\
\bottomrule
\end{robotwintable}

\subsection{GR-1 Tabletop}
\label{supp:gr1_task_results}
\begin{table}[!ht]
\centering
\caption{\textbf{Task success on GR-1 Tabletop.} The six baseline columns give the published success rates (\%)~\cite{starvlaBenchmarks}.
The final two columns count successful episodes out of 50 for the same \modelname{} checkpoint. Across 24 tasks, it succeeds in 651/1,200 episodes (54.25\%) without classifier-free guidance (CFG) and 686/1,200 (57.17\%) with guidance scale 1.5.}
\label{tab:supp_gr1_per_task}
\small
\setlength{\tabcolsep}{2pt}
\begin{tabular*}{\linewidth}{@{\extracolsep{\fill}}lrrrrrrrr@{}}
\toprule
& \multicolumn{6}{c}{Published baselines (\%)} & \multicolumn{2}{c}{\modelname{}} \\
\cmidrule(lr){2-7}\cmidrule(l){8-9}
& & & \multicolumn{4}{c}{StarVLA (Qwen3)} & \multicolumn{2}{c}{Successful / evaluated} \\
\cmidrule(lr){4-7}
Task & VLAct & GR00T-N1.6 & GR00T & $\pi$ & OFT & FAST & No CFG & CFG 1.5 \\
\midrule
\multicolumn{9}{@{}l}{\emph{Place the object inside, then close the door or drawer}} \\
Bottle into cabinet & 55.4 & 51.5 & 46.0 & 26.0 & 30.0 & 38.0 & 33/50 & 35/50 \\
Can into drawer & 70.2 & 13.0 & 80.0 & 62.0 & 76.0 & 44.0 & 44/50 & 37/50 \\
Cup into drawer & 48.0 & 8.5 & 54.0 & 42.0 & 44.0 & 56.0 & 18/50 & 20/50 \\
Milk into microwave & 60.9 & 14.0 & 48.0 & 50.0 & 44.0 & 44.0 & 23/50 & 28/50 \\
Potato into microwave & 25.8 & 41.5 & 28.0 & 42.0 & 32.0 & 14.0 & 19/50 & 20/50 \\
Wine into cabinet & 64.6 & 16.5 & 46.0 & 32.0 & 36.0 & 14.0 & 26/50 & 33/50 \\
\addlinespace[4pt]
\multicolumn{9}{@{}l}{\emph{Move a novel object between the indicated locations}} \\
Cutting board to basket & 55.4 & 58.0 & 48.0 & 40.0 & 50.0 & 54.0 & 31/50 & 29/50 \\
Cutting board to cardboard box & 57.2 & 46.5 & 40.0 & 46.0 & 40.0 & 42.0 & 27/50 & 22/50 \\
Cutting board to pan & 68.3 & 68.5 & 68.0 & 60.0 & 70.0 & 58.0 & 37/50 & 38/50 \\
Cutting board to pot & 44.3 & 65.0 & 52.0 & 40.0 & 54.0 & 58.0 & 33/50 & 34/50 \\
Cutting board to tiered basket & 38.8 & 46.5 & 56.0 & 44.0 & 38.0 & 40.0 & 27/50 & 28/50 \\
Placemat to basket & 44.3 & 58.5 & 42.0 & 44.0 & 32.0 & 36.0 & 27/50 & 29/50 \\
Placemat to bowl & 68.3 & 57.5 & 44.0 & 52.0 & 58.0 & 38.0 & 29/50 & 26/50 \\
Placemat to plate & 66.5 & 63.0 & 48.0 & 50.0 & 52.0 & 42.0 & 32/50 & 31/50 \\
Placemat to tiered shelf & 24.0 & 28.5 & 18.0 & 28.0 & 24.0 & 18.0 & 14/50 & 14/50 \\
Plate to bowl & 59.1 & 57.0 & 60.0 & 52.0 & 60.0 & 52.0 & 27/50 & 25/50 \\
Plate to cardboard box & 40.6 & 43.5 & 50.0 & 40.0 & 50.0 & 30.0 & 19/50 & 28/50 \\
Plate to pan & 60.9 & 51.0 & 54.0 & 36.0 & 66.0 & 48.0 & 30/50 & 37/50 \\
Plate to plate & 70.2 & 78.7 & 70.0 & 48.0 & 68.0 & 50.0 & 35/50 & 38/50 \\
Tray to cardboard box & 64.6 & 51.5 & 38.0 & 34.0 & 44.0 & 28.0 & 29/50 & 29/50 \\
Tray to plate & 72.0 & 71.0 & 56.0 & 64.0 & 56.0 & 34.0 & 34/50 & 33/50 \\
Tray to pot & 64.6 & 64.5 & 50.0 & 44.0 & 62.0 & 46.0 & 24/50 & 30/50 \\
Tray to tiered basket & 46.2 & 57.0 & 36.0 & 50.0 & 54.0 & 36.0 & 19/50 & 30/50 \\
Tray to tiered shelf & 25.8 & 31.5 & 16.0 & 28.0 & 30.0 & 16.0 & 14/50 & 12/50 \\
\bottomrule
\end{tabular*}
\end{table}

\clearpage
\subsection{Physical xArm manipulation}
\label{supp:real_robot}
\begingroup
\setlength{\intextsep}{6pt}
\begin{figure}[!ht]
\centering
\includegraphics[width=\linewidth]{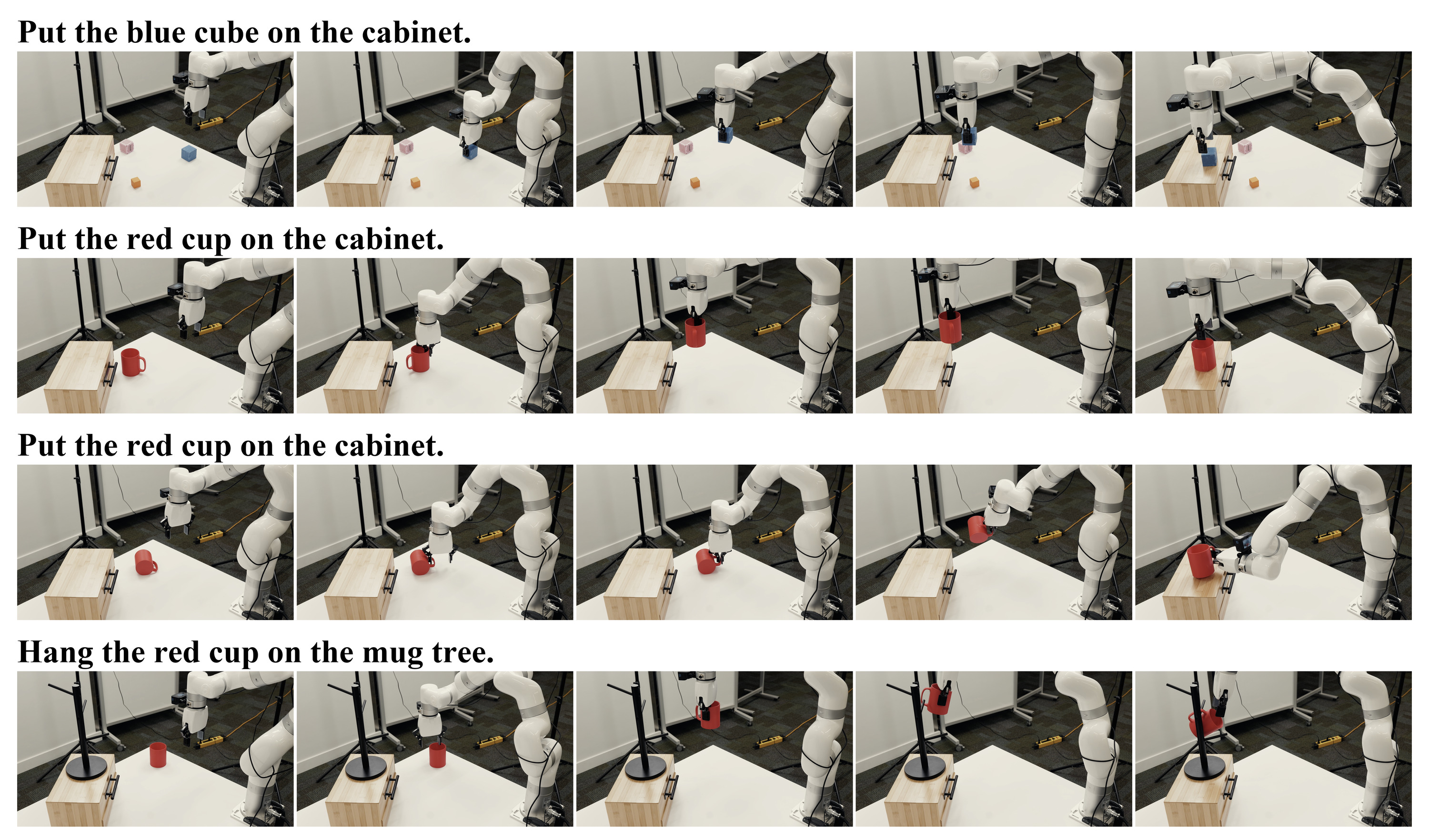}
\caption{\textbf{Physical xArm manipulation rollouts.}
Frames run left to right. In the middle rows, the red cup starts upright or on its side.}
\label{fig:supp_xarm_rollouts}
\end{figure}

\begin{table}[!ht]
\centering
\caption{\textbf{Main-paper results on the UFACTORY xArm~7.} We fine-tune Qwen3-VL-4B-Instruct with LoRA on 48 demonstrations per instruction. The four-policy comparison in the main paper also includes red-cup placement and hanging.}
\label{tab:supp_xarm_tasks}
\small
\begin{tabular*}{0.91\linewidth}{@{\extracolsep{\fill}}lr@{}}
\toprule
Instruction & \modelname{} success (\%) \\
\midrule
Open the drawer and place the blue cube inside & 50 \\
Place the blue cube on the cabinet & 56 \\
Place the blue cube on the green plate and close the drawer & 71 \\
\bottomrule
\end{tabular*}
\end{table}
\endgroup

\paragraph{Fine-tuning.}
For the four-policy xArm comparison in the main paper, the Qwen3 variant of \modelname{} uses Qwen3-VL-4B-Instruct as its deep flow block. We initialize this variant from our RoboTwin checkpoint and StarVLA-OFT from the StarVLA authors' RoboTwin checkpoint.
Both use rank-32 LoRA adapters ($\alpha=16$, zero dropout), including in the vision tower.
We additionally evaluate a \modelname{} checkpoint that uses $\pi_{0.5}$ as the deep flow block, fine-tuned with rank-32 LoRA adapters ($\alpha=16$).
For the $\pi_{0.5}$ baseline, we fine-tune the official base weights with its official LoRA configuration.
The adapters target attention and feed-forward layers in the Gemma-2B vision--language model (rank~16, $\alpha=16$) and the Gemma-300M action expert (rank~32, $\alpha=32$).
We freeze the pretrained language-model weights and fully fine-tune the SigLIP vision encoder and the action and time projections.

\paragraph{Prompt and proprioception.}
The $\pi_{0.5}$ variant of \modelname{} and the $\pi_{0.5}$ baseline use the same prompt, \texttt{Task: \{instruction\}, State: \{s1 s2 \ldots{} s8\};\textbackslash nAction:}, where \texttt{instruction} is the task instruction and \texttt{s1} through \texttt{s8} are the eight proprioceptive state values.

\paragraph{Effect of the initial cup pose.}
When the cup lies on its side, the robot inserts one gripper finger through the handle and rolls the cup until the handle clears the table, then grasps it to lift the cup. Cabinet placement succeeds in 16/20 episodes (80\%) for the Qwen3 variant of \modelname{} when the cup starts upright and 10/20 (50\%) when it starts on its side. The $\pi_{0.5}$ variant succeeds in 19/20 (95\%) and 15/20 (75\%) episodes, respectively.

\clearpage
\section{Additional experiment on RoboDojo}
\label{supp:robodojo}

We evaluate one multi-task \modelname{} on RoboDojo's simulated ARX X5 dual-arm robot~\cite{chen2026robodojo}. The benchmark covers 42 tasks across five dimensions. Each of the 12 generalization tasks appears in both standard and randomized scenes, giving 54 task settings. We run the official evaluation client on the benchmark layouts with seed~0. Score measures task progress on a scale of 0 to 100. Success rate counts only episodes that meet the task's completion criterion. For each metric, the benchmark averages the two generalization conditions first and then gives each of the five dimensions equal weight.

\paragraph{Policy and training.}
We initialize the deep flow block from Qwen3-VL-4B-Instruct and train all parameters for 150,000 steps on 3,500 RoboDojo demonstrations, the only robot data used. The inputs are the task instruction, RGB images from the head and both wrists, and the current joint state encoded in 256 bins. Before generating actions, the policy describes the gripper state, what it has already done, and its next plan. It carries its own description of completed work into the next query. In a bowl-stacking rollout, for example, it records that it has moved one bowl to the middle of the workspace before reaching for the next bowl.

We supervise the text with cross-entropy and train the action flow by exact likelihood with Gaussian noise of standard deviation 0.05 in normalized action space. At inference the policy generates the text greedily and samples 50 steps of absolute joint and gripper targets (14 coordinates per step) at unit temperature. After one score-denoising step, it executes the first 16 commands at 25\,Hz before reading the cameras and replanning.

\begin{table}[!ht]
\centering
\caption{\textbf{RoboDojo simulation results.} \modelname{} is our local evaluation. Reference results come from the November 22, 2026 VLA leaderboard~\cite{robodojoLeaderboard}. The three StarVLA policies start from the same Qwen3-VL-4B-Instruct backbone as ours and train for 100,000 steps. WALL-OSS-1.0-lite is the highest-scoring VLA entry in that snapshot.}
\label{tab:supp_dojo_overall}
\small
\begin{tabular*}{0.84\linewidth}{@{\extracolsep{\fill}}lrr@{}}
\toprule
Policy & Mean score (0--100) & Success rate (\%) \\
\midrule
\textbf{\modelname{}} & 11.31 & 6.79 \\
StarVLA-OFT & 8.18 & 4.82 \\
StarVLA-GR00T & 8.25 & 4.67 \\
StarVLA-PI\_v3 & 10.81 & 7.51 \\
$\pi_{0.5}$ & 11.44 & 6.93 \\
WALL-OSS-1.0-lite & 42.59 & 34.97 \\
\bottomrule
\end{tabular*}
\end{table}

\begin{table}[!ht]
\centering
\caption{\textbf{Where the policy makes progress.} Standard and randomized generalization use the same 12 tasks. Their average contributes one dimension to Table~\ref{tab:supp_dojo_overall}.}
\label{tab:supp_dojo_dimensions}
\small
\begin{tabular*}{0.84\linewidth}{@{\extracolsep{\fill}}lrrr@{}}
\toprule
Dimension or condition & Tasks & Mean score & Success rate (\%) \\
\midrule
Generalization, standard scenes & 12 & 19.57 & 15.00 \\
Generalization, randomized scenes & 12 & 2.60 & 0.33 \\
Precision & 8 & 18.46 & 11.37 \\
Long-horizon execution & 8 & 17.72 & 6.75 \\
Memory & 6 & 8.63 & 7.67 \\
Open-vocabulary instructions & 8 & 0.65 & 0.50 \\
\bottomrule
\end{tabular*}
\end{table}

The precision tasks illustrate the difference between partial progress and completion. Tube insertion scores 52.8 with 38.0\% success, while screw fastening scores 14.4 with 2.9\% success. Generalization under scene randomization and open-vocabulary instruction following remain difficult for this policy. Tables~\ref{tab:supp_dojo_tasks_a} and~\ref{tab:supp_dojo_tasks_b} give the individual results. The companion webpage shows 20 selected successful rollouts from the three policy cameras.

\paragraph{Other training configurations.}
At 90,000 steps, the same run scores 10.63 with 6.70\% success over the available settings. The equation-solving result was unavailable at that checkpoint. Two separate 100,000-step runs give further context. The run with an earlier set of text labels scores 9.45 with 5.72\% success. The run with relative joint actions and image augmentation scores 6.73 with 3.43\% success.

\clearpage
\begin{table}[!ht]
\centering
\caption{\textbf{RoboDojo generalization tasks.} The same 12 tasks are evaluated under standard and randomized conditions. For each policy we report the benchmark score and the success rate (SR, \%). Baseline results come from the RoboDojo simulation leaderboard~\cite{robodojoLeaderboard}.}
\label{tab:supp_dojo_tasks_a}
\widetablesize
\setlength{\tabcolsep}{2pt}
\begin{tabular*}{\linewidth}{@{\extracolsep{\fill}}lrrrrrrrrrr@{}}
\toprule
& \multicolumn{2}{c}{\modelname{}} & \multicolumn{2}{c}{StarVLA-OFT} & \multicolumn{2}{c}{StarVLA-GR00T} & \multicolumn{2}{c}{StarVLA-PI\_v3} & \multicolumn{2}{c}{$\pi_{0.5}$} \\
\cmidrule(lr){2-3}\cmidrule(lr){4-5}\cmidrule(lr){6-7}\cmidrule(lr){8-9}\cmidrule(lr){10-11}
Task & Score & SR & Score & SR & Score & SR & Score & SR & Score & SR \\
\midrule
\multicolumn{11}{@{}l}{\emph{Generalization (standard)}} \\
Stack bowls & 51.2 & 44.0 & 37.0 & 32.0 & 45.8 & 40.0 & 44.8 & 40.0 & 76.0 & 72.0 \\
Push T & 0.0 & 0.0 & 0.0 & 0.0 & 0.0 & 0.0 & 0.0 & 0.0 & 0.0 & 0.0 \\
Pack objects into box & 3.0 & 0.0 & 5.2 & 0.0 & 10.3 & 2.7 & 8.5 & 1.3 & 22.8 & 4.0 \\
Fold clothes & 37.6 & 32.0 & 29.1 & 24.0 & 33.6 & 28.0 & 47.7 & 41.3 & 48.0 & 38.7 \\
Hang mugs & 7.2 & 0.0 & 8.2 & 1.3 & 8.7 & 0.0 & 10.2 & 1.3 & 9.5 & 0.0 \\
Sweep blocks & 0.0 & 0.0 & 1.3 & 1.3 & 1.3 & 1.3 & 0.0 & 0.0 & 0.0 & 0.0 \\
Pour liquid into cup & 40.0 & 40.0 & 28.0 & 28.0 & 34.7 & 34.7 & 36.0 & 36.0 & 28.0 & 28.0 \\
Make toast & 8.0 & 0.0 & 6.0 & 0.0 & 9.0 & 1.3 & 8.0 & 0.0 & 9.3 & 1.3 \\
Arrange largest number & 10.2 & 4.0 & 4.8 & 1.3 & 2.9 & 0.0 & 4.0 & 0.0 & 5.1 & 1.3 \\
Sort nesting dolls by size & 16.0 & 16.0 & 4.0 & 4.0 & 1.3 & 1.3 & 21.3 & 21.3 & 10.7 & 10.7 \\
Store laptop and headphones & 14.4 & 4.0 & 22.7 & 8.0 & 8.5 & 1.3 & 21.3 & 9.3 & 19.2 & 9.3 \\
Stack blocks & 47.2 & 40.0 & 14.8 & 8.0 & 11.2 & 4.0 & 27.1 & 22.7 & 22.5 & 13.3 \\
\addlinespace[3pt]
\multicolumn{11}{@{}l}{\emph{Generalization (randomized)}} \\
Stack bowls & 6.0 & 0.0 & 2.2 & 0.0 & 1.4 & 0.0 & 2.4 & 0.0 & 14.2 & 4.0 \\
Push T & 0.0 & 0.0 & 0.0 & 0.0 & 0.0 & 0.0 & 0.0 & 0.0 & 0.0 & 0.0 \\
Pack objects into box & 3.0 & 0.0 & 1.1 & 0.0 & 3.5 & 0.0 & 7.1 & 0.0 & 15.4 & 1.3 \\
Fold clothes & 3.2 & 0.0 & 6.9 & 6.7 & 14.7 & 12.0 & 21.9 & 20.0 & 16.5 & 9.3 \\
Hang mugs & 5.2 & 0.0 & 0.6 & 0.0 & 0.6 & 0.0 & 2.0 & 0.0 & 5.0 & 0.0 \\
Sweep blocks & 0.0 & 0.0 & 0.0 & 0.0 & 0.0 & 0.0 & 0.0 & 0.0 & 0.0 & 0.0 \\
Pour liquid into cup & 4.0 & 4.0 & 0.0 & 0.0 & 0.0 & 0.0 & 0.0 & 0.0 & 1.3 & 1.3 \\
Make toast & 4.0 & 0.0 & 1.0 & 0.0 & 1.3 & 0.0 & 2.3 & 0.0 & 2.7 & 0.0 \\
Arrange largest number & 1.4 & 0.0 & 0.2 & 0.0 & 0.0 & 0.0 & 0.3 & 0.0 & 0.4 & 0.0 \\
Sort nesting dolls by size & 0.0 & 0.0 & 0.0 & 0.0 & 0.0 & 0.0 & 0.0 & 0.0 & 0.0 & 0.0 \\
Store laptop and headphones & 3.2 & 0.0 & 4.5 & 0.0 & 1.9 & 0.0 & 3.7 & 0.0 & 13.1 & 1.3 \\
Stack blocks & 1.2 & 0.0 & 0.2 & 0.0 & 0.2 & 0.0 & 0.6 & 0.0 & 1.2 & 0.0 \\
\bottomrule
\end{tabular*}
\end{table}

\clearpage

\begin{table}[!ht]
\centering
\caption{\textbf{RoboDojo precision, long-horizon, memory, and open tasks.} Each row gives the benchmark score and success rate (SR, \%) for one task. Baseline results come from the RoboDojo simulation leaderboard~\cite{robodojoLeaderboard}.}
\label{tab:supp_dojo_tasks_b}
\widetablesize
\setlength{\tabcolsep}{2pt}
\begin{tabular*}{\linewidth}{@{\extracolsep{\fill}}lrrrrrrrrrr@{}}
\toprule
& \multicolumn{2}{c}{\modelname{}} & \multicolumn{2}{c}{StarVLA-OFT} & \multicolumn{2}{c}{StarVLA-GR00T} & \multicolumn{2}{c}{StarVLA-PI\_v3} & \multicolumn{2}{c}{$\pi_{0.5}$} \\
\cmidrule(lr){2-3}\cmidrule(lr){4-5}\cmidrule(lr){6-7}\cmidrule(lr){8-9}\cmidrule(lr){10-11}
Task & Score & SR & Score & SR & Score & SR & Score & SR & Score & SR \\
\midrule
\multicolumn{11}{@{}l}{\emph{Precision}} \\
Fasten screws & 14.4 & 2.9 & 5.7 & 0.7 & 2.4 & 0.0 & 6.5 & 0.0 & 15.1 & 2.7 \\
Insert tubes & 52.8 & 38.0 & 52.8 & 40.7 & 34.9 & 20.0 & 51.7 & 38.7 & 17.9 & 3.3 \\
Plug in charger & 0.0 & 0.0 & 2.7 & 2.7 & 1.3 & 1.3 & 2.0 & 2.0 & 0.0 & 0.0 \\
Pour balls into vase & 8.0 & 8.0 & 6.0 & 6.0 & 3.3 & 3.3 & 2.7 & 2.7 & 13.3 & 13.3 \\
Play xylophone & 2.0 & 2.0 & 0.0 & 0.0 & 1.3 & 1.3 & 0.0 & 0.0 & 0.0 & 0.0 \\
Deposit coin & 7.6 & 2.0 & 2.4 & 0.0 & 3.7 & 0.7 & 3.6 & 1.3 & 3.2 & 0.7 \\
Insert key & 12.9 & 0.0 & 12.0 & 0.0 & 11.4 & 0.0 & 12.4 & 0.0 & 11.9 & 0.0 \\
Build tower & 50.0 & 38.0 & 47.1 & 31.3 & 18.0 & 10.7 & 63.2 & 55.3 & 37.7 & 24.0 \\
\addlinespace[3pt]
\multicolumn{11}{@{}l}{\emph{Long-horizon}} \\
Put bottles into dustbin & 47.9 & 30.0 & 41.7 & 24.0 & 51.6 & 35.3 & 68.7 & 56.7 & 79.9 & 69.3 \\
Play tic-tac-toe & 23.7 & 6.0 & 14.5 & 0.0 & 17.3 & 1.3 & 6.4 & 0.0 & 8.2 & 1.3 \\
Classify objects & 5.8 & 0.0 & 4.0 & 0.7 & 6.1 & 2.0 & 5.9 & 0.7 & 24.7 & 12.7 \\
Fill pen holder & 10.3 & 0.0 & 10.1 & 1.3 & 16.8 & 4.0 & 22.6 & 10.7 & 23.2 & 7.3 \\
Fill egg holder & 0.6 & 0.0 & 0.3 & 0.0 & 0.3 & 0.0 & 1.0 & 0.0 & 2.2 & 0.0 \\
Organize table & 37.5 & 2.0 & 20.3 & 0.0 & 22.7 & 0.0 & 25.2 & 2.0 & 23.3 & 0.0 \\
Play stacking toy & 0.0 & 0.0 & 0.0 & 0.0 & 0.0 & 0.0 & 0.0 & 0.0 & 0.0 & 0.0 \\
Make kong & 16.0 & 16.0 & 23.3 & 23.3 & 14.7 & 14.7 & 18.0 & 18.0 & 26.7 & 26.7 \\
\addlinespace[3pt]
\multicolumn{11}{@{}l}{\emph{Memory}} \\
Cover blocks & 38.5 & 34.0 & 1.1 & 0.7 & 13.8 & 6.7 & 5.5 & 2.7 & 19.1 & 13.3 \\
Match and pick from conveyor & 10.0 & 10.0 & 9.3 & 9.3 & 19.3 & 19.3 & 21.3 & 21.3 & 14.0 & 14.0 \\
Swap T & 0.0 & 0.0 & 0.0 & 0.0 & 0.0 & 0.0 & 0.0 & 0.0 & 0.7 & 0.7 \\
Press by number & 0.0 & 0.0 & 0.0 & 0.0 & 0.0 & 0.0 & 0.0 & 0.0 & 0.0 & 0.0 \\
Imitate sorting sequence & 1.3 & 0.0 & 0.0 & 0.0 & 0.4 & 0.0 & 0.7 & 0.0 & 1.6 & 0.0 \\
Swap blocks & 2.0 & 2.0 & 0.0 & 0.0 & 0.0 & 0.0 & 0.0 & 0.0 & 0.0 & 0.0 \\
\addlinespace[3pt]
\multicolumn{11}{@{}l}{\emph{Open}} \\
Align blocks & 0.0 & 0.0 & 0.0 & 0.0 & 0.0 & 0.0 & 0.0 & 0.0 & 0.0 & 0.0 \\
Solve equation & 0.0 & 0.0 & 0.0 & 0.0 & 0.0 & 0.0 & 0.0 & 0.0 & 0.0 & 0.0 \\
Stack blocks by language & 1.2 & 0.0 & 0.5 & 0.0 & 0.0 & 0.0 & 0.0 & 0.0 & 1.7 & 0.0 \\
General pickup & 4.0 & 4.0 & 10.7 & 10.7 & 15.3 & 15.3 & 16.0 & 16.0 & 12.0 & 12.0 \\
Classify objects by language & 0.0 & 0.0 & 0.1 & 0.0 & 0.3 & 0.0 & 0.3 & 0.0 & 0.6 & 0.0 \\
Pick from conveyor by image & 0.0 & 0.0 & 0.0 & 0.0 & 0.0 & 0.0 & 0.0 & 0.0 & 1.3 & 1.3 \\
Store tools in toolbox & 0.0 & 0.0 & 0.0 & 0.0 & 0.0 & 0.0 & 0.0 & 0.0 & 0.2 & 0.0 \\
Pour by language & 0.0 & 0.0 & 0.0 & 0.0 & 0.0 & 0.0 & 0.0 & 0.0 & 0.0 & 0.0 \\
\bottomrule
\end{tabular*}
\end{table}

\end{document}